\documentclass[11pt, a4paper, logo, onecolumn]{spatialrt}
\usepackage{multirow}
\usepackage{array}
\usepackage{bm}

\usepackage[capitalize,noabbrev]{cleveref}
\crefname{appendix}{Appendix}{Appendices}
\Crefname{appendix}{Appendix}{Appendices}

\newcommand{\ours}{SpatialRT}

\newcommand{\world}{SpatialWorld}

\newcommand{\compactparagraph}[1]{\vspace{2pt}\noindent\textbf{#1.}\enspace}

\runningtitle{SpatialRT: Over 200\texttimes{} Acceleration for Photorealistic Embodied Simulation}
\githublink{https://github.com/SHAILAB-IPEC/SpatialRT}

\title{\ours: Over 200\texttimes{} Acceleration for\\Photorealistic Embodied Simulation}

\author{%
  \bfseries Xukun Qin$^{1,\ast}$, Pingrui Zhang$^{1,\ast}$, Haotian Wang$^{1,\ast}$, Xianqiang Gao$^{1}$, Zhongrui You$^{1}$, Junli Liu$^{1}$,\\
  \bfseries Delin Qu$^{1}$, Jiacheng Bao$^{1}$, Haoran Yang$^{1}$, Zhen Li$^{1}$, Dong Wang$^{1}$, Zhigang Wang$^{1}$, Bin Zhao$^{1,2,\dagger}$%
}

\correspondingauthor{%
  {\itshape $^{1}$Shanghai Artificial Intelligence Laboratory;\enspace $^{2}$Northwestern Polytechnical University}\\
  {\normalfont\footerfont $^\ast$Equal contribution.\enspace $^\dagger$Corresponding author.\enspace Email: \href{mailto:qinxukun@pjlab.org.cn}{\texttt{qinxukun@pjlab.org.cn}}, \href{mailto:binzhao111@gmail.com}{\texttt{binzhao111@gmail.com}}}%
}

\titleteaser{
\noindent\begin{minipage}{\textwidth}
  \centering
  \setlength{\parskip}{0pt}
  \includegraphics[width=\linewidth]{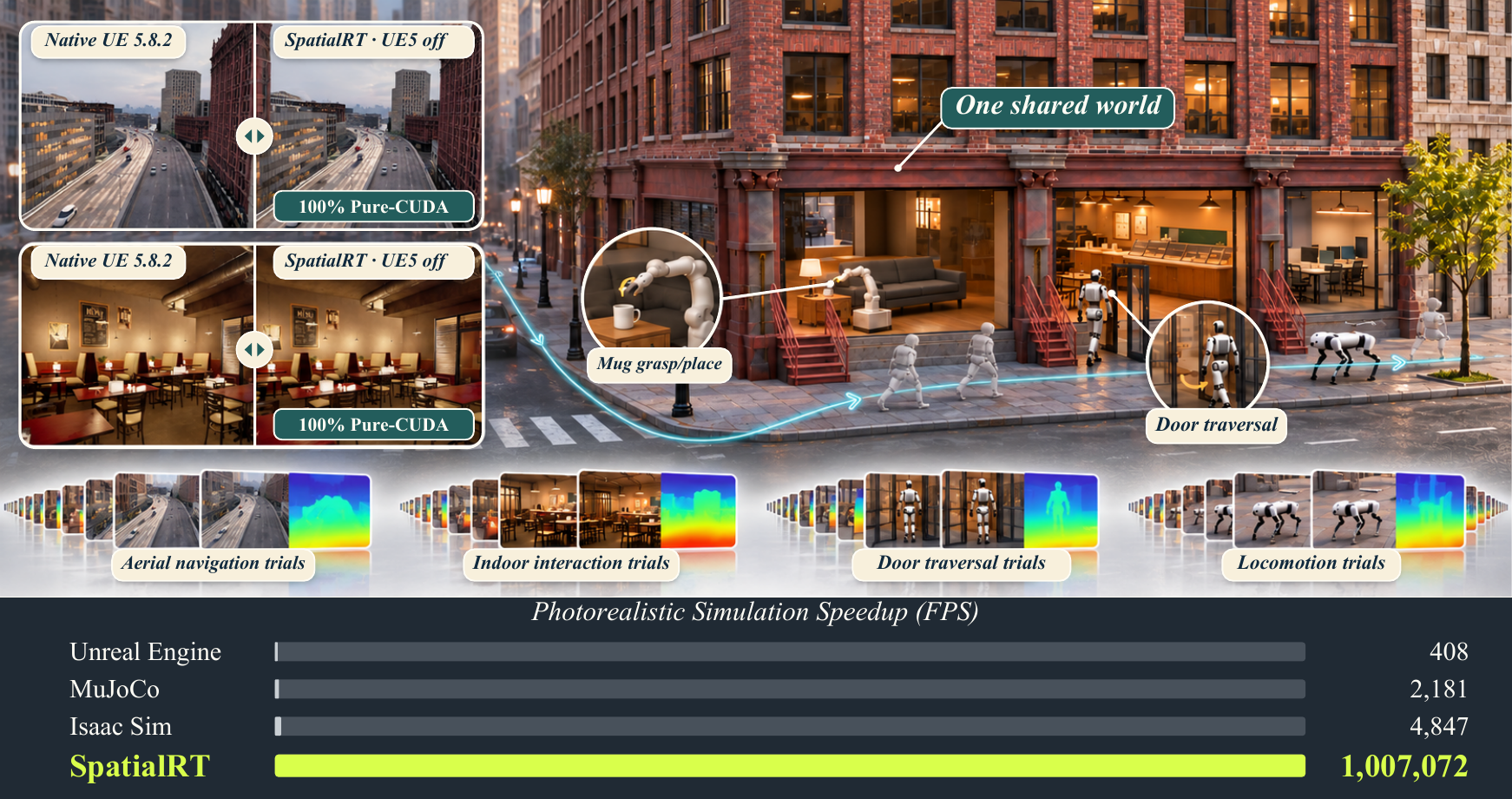}\par
  \captionsetup{font=footnotesize,aboveskip=3.5pt,belowskip=0pt}
  \captionof{figure}{\textbf{\ours{} overview.} Completely decoupling physics from pure-CUDA rendering unlocks $65{,}535$ concurrent photorealistic worlds across flight, manipulation, doorway traversal, and legged locomotion (top), propelling single-RTX~4090 throughput past $1\text{M}$\,FPS---\textbf{208\texttimes{}--2,466\texttimes{}} faster than native UE~5.8.2 Vulkan, MuJoCo+EGL, and Isaac Sim~6.2 Hydra RTX on complex indoor scenes (bottom; \cref{tab:robolab_dual}) and \textbf{342\texttimes{}--1,427\texttimes{}} across multi-GPU RL (\cref{tab:throughput}).}
  \label{fig:teaser}
\end{minipage}\par\vspace{5pt}
}

\begin{document}
\begin{abstract}
Training generalist embodied agents requires massive closed-loop interaction across manipulation, legged locomotion, indoor navigation, and 3D flight within a continuous physical world.
Yet existing simulators lock physics engines to heavyweight graphics pipelines, creating a severe visual concurrency wall: opening photorealistic cameras collapses single-GPU concurrency to at most a thousand worlds and stalls online training on headless AI compute clusters.
We present \textbf{\ours{}}, a standalone pure-CUDA rendering engine that completely decouples physics simulation from visual rendering, paired with \world{}, a city-scale interactive world connecting urban streets and airspace to enterable multi-story interiors.
\textbf{\ours{}} compiles static scene geometry and photorealistic global illumination within seconds into one shared $\mathcal{O}(1)$ GPU scene cache, fusing it entirely in CUDA registers by metric depth with dynamic articulated robots, manipulated objects, and peer agents stepped by any physics backend.
Drop-in compatible with Unreal Engine~5, Isaac Lab, RoboLab, and MuJoCo in two lines of Python, \textbf{\ours{}} unlocks unprecedented single-GPU photorealistic concurrency across \textbf{65,535} parallel environments (\textbf{64\texttimes{}} beyond prior workstation peaks) at \textbf{1.01M}\,FPS (\textbf{208\texttimes{}--2,466\texttimes{}} over complex-scene simulators) across headless datacenter and desktop GPUs.
Complementing this runtime, \world{} unites $17{,}288$ two-story indoor venues, $50{,}202$ automatic doors, and $2.07\text{M}+$ graspable objects with Matterport3D, InternScenes, OpenFlyV2, and our zero-leakage \world{}-Bench.
Across multi-GPU clusters, \textbf{\ours{}} delivers \textbf{342\texttimes{}--1,427\texttimes{}} photorealistic simulation acceleration across embodied RL workloads (\textbf{378\texttimes{}} across $48$ GPUs and \textbf{397.7\texttimes{}} on $1.1\text{B}$ OpenFlyV2 VLA rollouts), accelerates end-to-end online reinforcement learning and interactive imitation by \textbf{41.3\texttimes{}--140.9\texttimes{}}, and enables co-resident $6\text{B}$ world-action model post-training on headless $80$\,GiB GPUs (\textbf{5.6\texttimes{}} faster multi-frame rendering, \textbf{2.4\texttimes{}} rollout and \textbf{3.3\texttimes{}} coupled training speedup) with direct zero-shot deployment in live native Unreal Engine~5.8.2.
\end{abstract}

\maketitle

\section{Introduction}
\label{sec:intro}

Foundation models in language and vision scaled once training pipelines executed end-to-end as batched GPU tensor operations over unified datasets.
Embodied intelligence now faces a parallel transition from offline replay on static demonstrations to closed-loop online learning.
Policies trained purely offline accumulate compounding drift under contact slip, dynamic obstacles, and aerodynamic gusts~\cite{shah2023vint,gao2025openfly}.
Eliminating this drift demands massive closed-loop interaction---spanning policy-gradient reinforcement learning (PPO)~\cite{schulman2017ppo,wijmans2020ddppo}, group and flow post-training (GRPO, Flow-GRPO, EG-FPO)~\cite{shao2024deepseekmath,openflyv2_2026}, interactive expert imitation (DAgger)~\cite{ross2011dagger,krantz2020vlnce}, privileged-to-visual distillation, and online video-action co-training of multi-billion-parameter world-action models (WAMs)~\cite{li2026lingbotva,yuan2026fastwam}.
Because every camera pose in online learning depends on the evolving policy's latest actions, observations cannot be pre-rendered offline, making visual synthesis the primary wall-clock bottleneck across embodied AI.

\begin{table}[!t]
  \caption{\textbf{Capability comparison across embodied simulation platforms.} The three task columns distinguish outdoor navigation, indoor navigation and mobile manipulation.}
  \label{tab:platforms}
  \centering
  \begingroup
  \spatialrttablestyle
  \setlength{\tabcolsep}{2.8pt}\setlength{\extrarowheight}{0.6pt}\renewcommand{\arraystretch}{1.12}
  \newcommand{\platformpartialmark}{\ensuremath{\triangle}}
  \newcommand{\thdr}[1]{\shortstack[c]{\sffamily\bfseries #1}}
  \resizebox{\textwidth}{!}{%
  \begin{tabular}{@{}l*{10}{c}@{}}
    \toprule
    \addlinespace[2pt]
    \thdr{Platform} & \thdr{Multi-\\simulator} & \thdr{Multi-\\physics} & \thdr{Multi-\\agent} & \thdr{Photoreal.\\rendering} & \thdr{GPU graphics\\\textsf{\textbf{hardware required}}} & \thdr{$\mathcal{O}(1)$\\scene VRAM} & \thdr{Outdoor\\navigation} & \thdr{Indoor\\navigation} & \thdr{Mobile\\manip.} & \thdr{Single-GPU\\peak FPS $\uparrow$} \\
    \midrule
    RoboCasa~\citeyearpar{nasiriany2024robocasa} & \platformpartialmark & \nomark & \nomark & \yesmark & Raster & \nomark & \nomark & \yesmark & \yesmark & $\sim 2\mathrm{K}$ \\
    BEHAVIOR-1K~\citeyearpar{li2023behavior1k} & \nomark & \nomark & \platformpartialmark & \yesmark & RT cores & \nomark & \platformpartialmark & \yesmark & \yesmark & $\sim 8\mathrm{K}$ \\
    GRUtopia~\citeyearpar{wang2024grutopia} & \nomark & \nomark & \platformpartialmark & \yesmark & RT cores & \nomark & \platformpartialmark & \yesmark & \yesmark & $\sim 8\mathrm{K}$ \\
    RobotAgentBench~\citeyearpar{mao2026robotagentbench} & \nomark & \nomark & \nomark & \yesmark & RT cores & \nomark & \nomark & \yesmark & \yesmark & $\sim 8\mathrm{K}$ \\
    Habitat 3.0~\citeyearpar{puig2024habitat3} & \nomark & \nomark & \yesmark & \platformpartialmark & Raster & \platformpartialmark & \platformpartialmark & \yesmark & \yesmark & $>10\mathrm{K}$ \\
    Isaac Lab 3.0~\citeyearpar{isaaclab2026v3} & \platformpartialmark & \yesmark & \yesmark & \yesmark & no & \nomark & \platformpartialmark & \platformpartialmark & \yesmark & $50\mathrm{K}$ \\
    ManiSkill3~\citeyearpar{tao2025maniskill3} & \nomark & \platformpartialmark & \yesmark & \platformpartialmark & Raster & \nomark & \nomark & \platformpartialmark & \yesmark & $30\mathrm{K}$ \\
    AirSim~\citeyearpar{shah2018airsim} & \platformpartialmark & \platformpartialmark & \yesmark & \yesmark & Raster & \nomark & \yesmark & \yesmark & \nomark & 69 \\
    Madrona~\citeyearpar{rosenzweig2024madronarender} & \yesmark & \yesmark & \yesmark & \nomark & no & \platformpartialmark & \nomark & \platformpartialmark & \nomark & $>100\mathrm{K}$ \\
    SplatSim~\citeyearpar{qureshi2025splatsim} & \platformpartialmark & \platformpartialmark & \nomark & \yesmark & no & \nomark & \nomark & \nomark & \nomark & $\sim 100\mathrm{K}$ \\
    GaussGym~\citeyearpar{gaussgym2025} & \platformpartialmark & \platformpartialmark & \nomark & \yesmark & no & \nomark & \yesmark & \yesmark & \nomark & $100\mathrm{K}$ \\
    SPEAR~\citeyearpar{roberts2024spear} & \platformpartialmark & \yesmark & \yesmark & \yesmark & Raster & \nomark & \yesmark & \yesmark & \yesmark & $\sim 2.7\mathrm{K}$ \\
    SimWorld~\citeyearpar{simworld2025} & \nomark & \nomark & \yesmark & \yesmark & Raster & \nomark & \yesmark & \platformpartialmark & \nomark & 18 \\
    \midrule
    \rowcolor{trhlbest}\textbf{\ours{} (Ours)} & \yesmark & \yesmark & \yesmark & \yesmark & no & \yesmark & \yesmark & \yesmark & \yesmark & \textbf{1.01M} \\
    \bottomrule
  \end{tabular}}\par\vspace{2pt}
  \begin{minipage}{\textwidth}\scriptsize\color{trmuted}\raggedright
  \yesmark\ Supported, \platformpartialmark\ Partially or conditionally supported, \nomark\ Unsupported. Multi-physics refers to distinct physics backends. $\sim$ denotes an estimate performance.\\[1pt]
  \textbf{\ours{} peak.} ($80^2$ static+ESDF, $65{,}535$ worlds: $1.01\text{M}$\,FPS on RTX~4090, $543.8\text{K}$\,FPS on A800); with $11$ articulated robot links at $128^2$, \ours{} sustains $405.9\text{K}$\,FPS ($8{,}192$ worlds) on RTX~4090 and $65{,}535$ worlds ($220.1\text{K}$\,FPS) on A800 (\cref{tab:robolab_dual,tab:app_robolab_sweep}).\par
  \end{minipage}
  \endgroup
\end{table}

Two architectural barriers have prevented photorealistic embodied simulation from reaching massive concurrency (\cref{tab:platforms}).
First, \emph{tight physics--rendering coupling and the visual concurrency cliff}: while GPU physics engines already step tens of thousands of state-only worlds on a single card, enabling cameras binds simulation to monolithic graphics stacks such as Omniverse Hydra, UE5 RHI, or Vulkan.
Even with asset instancing and tiled camera batching, maintaining per-environment acceleration structures, graphics contexts, and render targets caps workstation GPUs at roughly $1{,}024$ worlds ($50\text{K}$\,FPS), while on headless datacenter GPUs (A100, A800, H100, H800) graphics-bound pipelines demand display-driver emulation and drop to tens or hundreds of frames per second at $>18$\,GiB per instance~\cite{roberts2024spear,openflyv2_2026}.
Existing compute-only raytracers and batch rasterizers~\cite{rosenzweig2024madronarender,tao2025maniskill3} bypass heavy engines only by discarding photorealistic global illumination for flat direct shading while still traversing scene triangle hierarchies every frame, whereas 3D Gaussian Splatting (3DGS)~\cite{kerbl20233dgs} simulators~\cite{qureshi2025splatsim,gaussgym2025} require lengthy per-scene optimization and introduce depth-corrupting floaters.
Second, \emph{world fragmentation imposed by this memory wall}: because graphics-coupled engines cannot hold city-scale exteriors and dense interactive interiors concurrently across parallel rollouts, manipulation suites~\cite{nasiriany2024robocasa,li2023behavior1k,mao2026robotagentbench} terminate at room walls while urban simulators~\cite{wu2025metaurban,simworld2025,gao2025openfly} enclose streets behind hollow building facades.

We introduce \ours{} (\cref{fig:teaser,fig:arch}), a standalone pure-CUDA rendering engine that completely decouples physics simulation from visual synthesis, paired with \world{} (\cref{fig:map_pipeline}), an enterable city-to-interior interactive metropolis.
Under \ours{}, any physics backend---GPU-PhysX, MuJoCo, UE5 Chaos, or AirSim---runs independently and emits only compact body pose tensors in GPU memory, while observation synthesis executes $100\%$ inside fused CUDA compute kernels with zero graphics APIs.
Exploiting the invariance of static architecture and global illumination across parallel rollouts, \ours{} compiles any 3D simulator stage, scan, or UE5 map within seconds into one shared, read-only $\mathcal{O}(1)$ GPU scene cache and composites it in CUDA registers by exact metric depth with dynamic robot links, manipulated objects, and peer agents.
Attached to unmodified RoboLab, Isaac Lab, MuJoCo, AirSim, and UE5 environments in two lines of Python, \ours{} raises photorealistic visual simulation to the concurrency scale of state-only physics for the first time---sustaining $65{,}535$ concurrent environments ($0.08$\,MiB/env) and $1.01\text{M}$\,FPS on a single GPU.

Breaking the $\mathcal{O}(1)$ scene-memory barrier in turn makes city-scale indoor--outdoor online training practical.
Built in Unreal Engine~5.8.2 through designer room templates, parametric diversification, semantic storefront alignment, and human physical verification, \world{} populates thousands of urban buildings with $17{,}288$ enterable two-story interiors, $50{,}202$ automatic doors, and $2.07\text{M}+$ graspable objects, enabling policies trained at massive concurrency in \ours{} to deploy zero-shot into live native UE~5.8.2.
Our contributions are fourfold:
\begin{enumerate}
  \setlength{\itemsep}{1pt}\setlength{\parskip}{0pt}\setlength{\topsep}{2pt}
  \item[(1)] \textbf{Physics-Decoupled Pure-CUDA Rendering Engine (\cref{sec:arch}):} We decouple observation synthesis from host physics and graphics stacks into a four-kernel pure-CUDA operator ($2\text{--}6$\,s baking, training-free, floater-free, exact multi-agent 3D occlusion) that attaches to stock simulators in two lines and unlocks $65{,}535$ concurrent environments ($64\times$ over prior workstation peaks) at $1.01\text{M}$\,FPS on one GPU.
  \item[(2)] \textbf{\world{} Unified City-to-Interior Environment (\cref{sec:worlds}):} We build and release a continuous city-to-interior UE~5.8.2 metropolis uniting $17{,}288$ enterable two-story venues, $50{,}202$ automatic doors, and $2.07\text{M}+$ graspable objects across five robot embodiments, accompanied by ready-to-run scene caches for Matterport3D, InternScenes, and OpenFlyV2 and the open $3{,}600$-episode \world{}-Bench task suite.
  \item[(3)] \textbf{Over $200\times$ Simulation \& Cluster Online-Learning Acceleration (\cref{sec:exp_sys}):} \ours{} accelerates single-GPU complex-scene simulation by $208{\times}\text{--}2{,}466{\times}$, reaches $893\text{K}$\,FPS across $48$ A800 GPUs ($378\times$ over native UE5) and $501.6\text{K}$\,FPS on $1.10\text{B}$ OpenFlyV2 \texttt{AeroBrain-1B} rollouts ($397.7\times$ simulation speedup), and drives $41.3{\times}$--$140.9{\times}$ end-to-end speedups across online RL and DAgger VLN alongside co-resident $6\text{B}$ WAM post-training on headless $80$\,GiB GPUs ($5.6\times$ multi-frame render speedup, $3.29\times$ coupled training speedup).
  \item[(4)] \textbf{Unified Zero-Shot Transfer to Live UE~5.8.2 (\cref{sec:exp_manip_indoor,sec:exp_aerial}):} One decoupled runtime trains frictional grasping ($75.0\%$), street-to-lobby legged locomotion ($75.0\%$ in $2.8$\,min), full 72-building R2R-CE ($69.7$\,min vs.\ $48.0$\,h, generalizing across all $11/11$ unseen houses), $1.10\text{B}$ OpenFlyV2 post-training ($80.0\%$ unseen live-UE5 SR, $0.0\%$ collisions), and 3D canyon flight ($93.8\%$ collision-free), deploying zero-shot into live native UE~5.8.2.
\end{enumerate}

\section{Related Work}
\label{sec:related}

\compactparagraph{Light-Field Probes, Panoramas \& 3DGS Simulators}
Spherical RGB-depth probes were originally designed for single-camera game shading~\cite{mcguire2017lightfield}, whereas early VLN suites cached discrete $360^\circ$ panoramas~\cite{anderson2018r2r,mirowski2018streetlearn} on fixed viewpoint graphs without continuous 6-DoF translation parallax, metric depth occlusion, or moving bodies.
Recent 3DGS~\cite{kerbl20233dgs} simulators such as SplatSim~\cite{qureshi2025splatsim} and GaussGym~\cite{gaussgym2025} support real-to-sim capture, yet require tens of minutes of per-scene optimization, per-frame Gaussian sorting, and suffer geometric floaters on glass, sky, and walls that corrupt depth-guided control.
\ours{} transforms metric spherical probes into a training-free, floater-free pure-CUDA operator baked in seconds and fused in registers with dynamic articulated actors.

\compactparagraph{GPU Batch Simulators, Compute Raytracers \& Embodied Worlds}
Isaac Gym and Isaac Lab~\cite{makoviychuk2021isaacgym,mittal2023orbit} vectorized GPU physics, yet coupling visual sensors to Omniverse Hydra---even with USD asset instancing and \texttt{TiledCamera} batching---caps photorealistic single-GPU concurrency near $1{,}024$ environments ($50\text{K}$\,FPS) due to per-environment acceleration structures and render targets, while suffering steep software-emulation slowdowns or display-driver barriers on headless compute clusters.
Kit-less compute renderers---including Madrona~\cite{shacklett2023madrona,rosenzweig2024madronarender}, ManiSkill3~\cite{tao2025maniskill3}, and Isaac Lab's lightweight \texttt{Newton Warp} direct-lighting raytracer---eliminate heavy GUI processes, but sacrifice photorealistic global illumination and still traverse triangle hierarchies every frame, preventing million-FPS scaling on multi-million-triangle cities.
Consequently, indoor suites~\cite{nasiriany2024robocasa,li2023behavior1k,puig2024habitat3,internscenes2025,bharadhwaj2024roboagent,wang2024grutopia,zhang2025moma,mao2026robotagentbench} end at room walls while urban UE5 platforms~\cite{roberts2024spear,zhong2024unrealzoo,wu2025metaurban,simworld2025} surround streets with hollow facades at tens to hundreds of FPS; \ours{} and \world{} unify both regimes at $\mathcal{O}(1)$ static scene memory.

\compactparagraph{Online Embodied Learning \& World-Action Models}
Recent policies advance spatial representation, active perception, and cross-modal reasoning~\cite{shah2023vint,krantz2020vlnce,zhang2026cross,wang2026cosmo,lan2026ezcam}, yet overcoming deployment drift requires closed-loop online rollouts across manipulation~\cite{tao2025maniskill3}, indoor navigation~\cite{wijmans2020ddppo,s2e2026iclr,xnavdp2025shail}, agile flight~\cite{xu2024omnidrones,kulkarni2025aerialgym,xu2025navrl,yu2024flightbench}, interactive DAgger~\cite{ross2011dagger,krantz2020vlnce}, flow post-training~\cite{wang2024traveluav,gao2025openfly,openflyv2_2026}, and multi-billion-parameter WAMs~\cite{li2026lingbotva,yuan2026fastwam}.
By decoupling rendering from graphics stacks into a sub-megabyte-per-world CUDA operator, \ours{} co-resides directly on $80$\,GiB training GPUs alongside $1\text{B--}6\text{B}$ foundation models to stream massive online rollouts in-process.

\section{\ours{} Method}
\label{sec:arch}

\begin{figure}[!t]
  \centering
  \includegraphics[width=\textwidth,trim=8.8bp 7.5bp 11.2bp 7.0bp,clip]{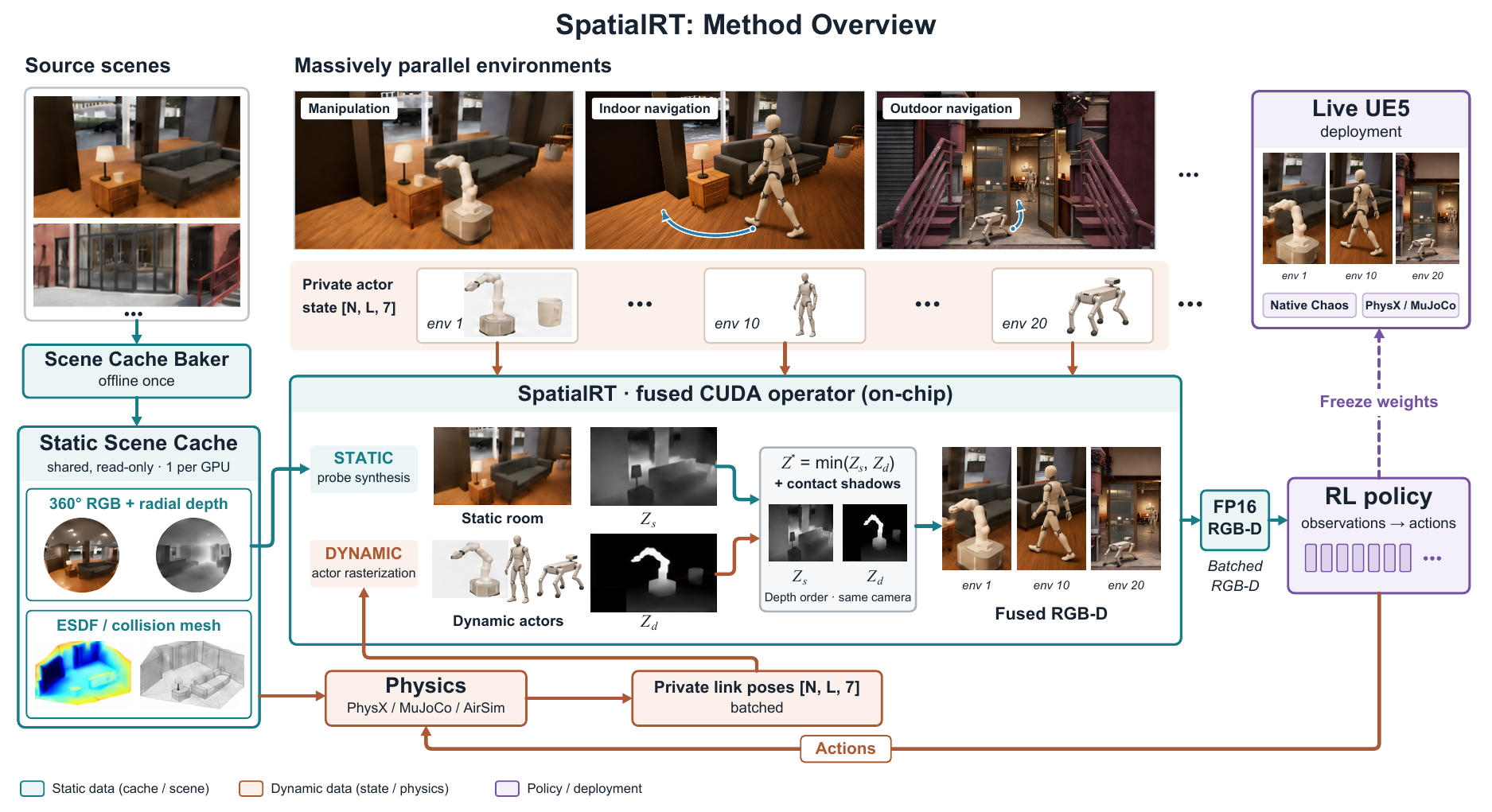}
  \caption{\textbf{Overview of the physics-decoupled \ours{} pure-CUDA architecture.}
  Offline baking (left) compiles complex 3D environments into one shared, read-only $\mathcal{O}(1)$ GPU scene cache of $360^\circ$ RGB-D probes and signed distance fields.
  At runtime (center), any physics engine steps dynamics independently and passes compact pose tensors in GPU memory to our fused pure-CUDA operator, which composites static global illumination with dynamic robots, objects, and peer agents in registers to unlock $65{,}535$-world concurrency and zero-shot live UE~5.8.2 transfer (right).}
  \label{fig:arch}
\end{figure}

\subsection{Decoupling Physics Simulation from Pure-CUDA Rendering}
\label{sec:factorization}

Monolithic simulators bind physics stepping and camera rendering inside one engine process, forcing every parallel environment to allocate graphics contexts, acceleration structures, and scene-graph nodes across tens of millions of background triangles.
This coupling explains why GPU physics alone scales to tens of thousands of concurrent worlds, yet turning on photorealistic visual observations immediately collapses single-GPU capacity by one to three orders of magnitude.

\ours{} breaks this bottleneck by decoupling physics engines from visual synthesis across a clean GPU tensor boundary (\cref{fig:arch}).
During closed-loop rollouts across $N$ parallel worlds (with $K \ge 1$ agents per world, yielding $B = N \times K$ concurrent cameras), the host physics backend---whether GPU-PhysX~5, MuJoCo, UE5 Chaos, or AirSim---evolves contact and rigid-body dynamics independently and exposes only compact pose tensors $\mathbf{T} \in \mathbb{R}^{N \times L \times 7}$ on the GPU.
Across all $B$ cameras, the static architecture and global illumination---spanning $10^5\text{--}10^8$ triangles---are invariant, whereas only articulated robot links, manipulated objects, automatic doors, and peer agents move ($10^2\text{--}10^4$ triangles per world).
\ours{} therefore pins the static world \emph{once} in shared GPU memory ($\mathcal{O}(1)$ static scene VRAM) and synthesizes every pixel entirely inside CUDA registers by fusing two streams:
a photorealistic static RGB-D view $(\mathbf{I}_s, Z_s)$ queried from the shared scene cache, and a dynamic actor view $(\mathbf{I}_d, Z_d)$ rasterized on-chip from the pose tensor $\mathbf{T}$:
\begin{equation}
  Z^* = \min(Z_s, Z_d), \qquad
  \mathbf{I}^* =
  \begin{cases}
    \mathbf{I}_d, & \text{if } Z_d < Z_s, \\
    \sigma \mathbf{I}_s, & \text{otherwise},
  \end{cases}
  \label{eq:z_fuse}
\end{equation}
where $\sigma$ projects contact soft shadows onto static surfaces beneath dynamic bodies.
Register-level metric-depth fusion enforces exact 3D mutual occlusion across single- and multi-agent worlds---occluding robots behind walls ($Z_d > Z_s$) and rendering visible peers and wrist-camera workspaces with true 6-DoF parallax and metric depth---while reducing per-environment static VRAM overhead to zero.

\subsection{Offline Scene Baking \& Standalone 4-Kernel CUDA Execution}
\label{sec:cuda}

\compactparagraph{Engine-Independent Scene Cache Baking}
Before training, \ours{} compiles any metric 3D source---UE~5.8.2 worlds, Isaac or RoboLab USD stages, Unity or CARLA~\cite{dosovitskiy2017carla} maps, CAD assets, or 3D LiDAR-RGB scans---in $2\text{--}6$\,s into a self-contained static scene cache.
The cache stores two read-only GPU tensors:
\emph{(i)} a 3D spatial grid of $360^\circ$ sRGB and radial metric-depth probes capturing baked global illumination and occlusion geometry, and
\emph{(ii)} Euclidean signed distance fields (ESDFs) paired with watertight collision meshes for sub-millisecond GPU contact and obstacle queries (\cref{app:cuda}).

\compactparagraph{All-in-CUDA Register Synthesis}
At runtime, \ours{} executes $100\%$ inside four fused CUDA compute kernels ($405$\,KiB binary on \texttt{sm\_80}/\texttt{sm\_89}) on the training process's PyTorch \texttt{cudaStream}, with zero linkage to OpenGL, Vulkan, Omniverse Hydra, or UE5 RHI (\cref{alg:spatialrt}, \cref{app:cuda}).
At each step, dynamic link and object vertices are transformed from $\mathbf{T}$, shaded under dual-light hemisphere PBR with ACES tonemapping, and binned into $16{\times}16$ screen tiles, while \texttt{Thread 0} of each tile broadcasts the three nearest visibility-consistent $360^\circ$ probes via shared memory.
Every pixel thread solves an unrolled 5-step fixed-point spherical depth intersection against those three probes to recover continuous 6-DoF parallax depth $Z_s$ and blends their colors $\mathbf{C}_j$ at matched surface directions $\bm{\omega}_j$:
\begin{equation}
  \mathbf{I}_s = \frac{\sum_{j=1}^{3} w_j \mathbf{C}_j(\bm{\omega}_j)}{\sum_{j=1}^{3} w_j},
  \label{eq:probe_blend}
\end{equation}
where distance- and depth-residual weights $w_j$ preserve razor-sharp occlusion edges across doorways and corners (\cref{app:cuda}).
Each thread immediately fuses $(\mathbf{I}_s, Z_s)$ with on-chip \texttt{SharedTri[32]} dynamic triangles in registers via \eqref{eq:z_fuse} and flushes coalesced \texttt{FP16} RGB-D tensors directly into \texttt{tensor.data\_ptr()}---eliminating intermediate framebuffers, CPU round-trips, and per-world graphics allocations.

\subsection{Two-Line Simulator Drop-In \& Zero-Shot Live UE~5.8.2 Deployment}
\label{sec:physics}

Attaching \ours{} to unmodified RoboLab, Isaac Lab, MuJoCo~\cite{todorov2012mujoco}, or AirSim~\cite{shah2018airsim} tasks requires only two lines of Python.
The adapter strips host graphics-pipeline allocation prior to instantiation, extracts articulated USD/URDF meshes automatically, and writes batched CUDA RGB-D tensors directly into native simulator observation buffers (\cref{app:cuda}).
Freed from multi-gigabyte graphics contexts, $1\text{B--}6\text{B}$ VLA and WAM policies co-reside in the exact same process as multi-million-triangle photorealistic environments on headless $80$\,GiB datacenter GPUs.

At test time, trained policies deploy \emph{zero-shot} into live native Unreal Engine~5.8.2---with all visual observations rendered live by native UE5 Vulkan and \ours{} completely turned off (\cref{fig:arch})---running against native UE5 Chaos complex-mesh collisions for indoor/aerial navigation and localized $500$\,Hz PhysX or MuJoCo co-simulation for frictional manipulation.

\section{\world{}: Unified City-to-Interior Interactive Environment}
\label{sec:worlds}

\begin{figure}[!t]
  \centering
  \includegraphics[width=\textwidth,trim=0.8bp 1.2bp 1.8bp 3.5bp,clip]{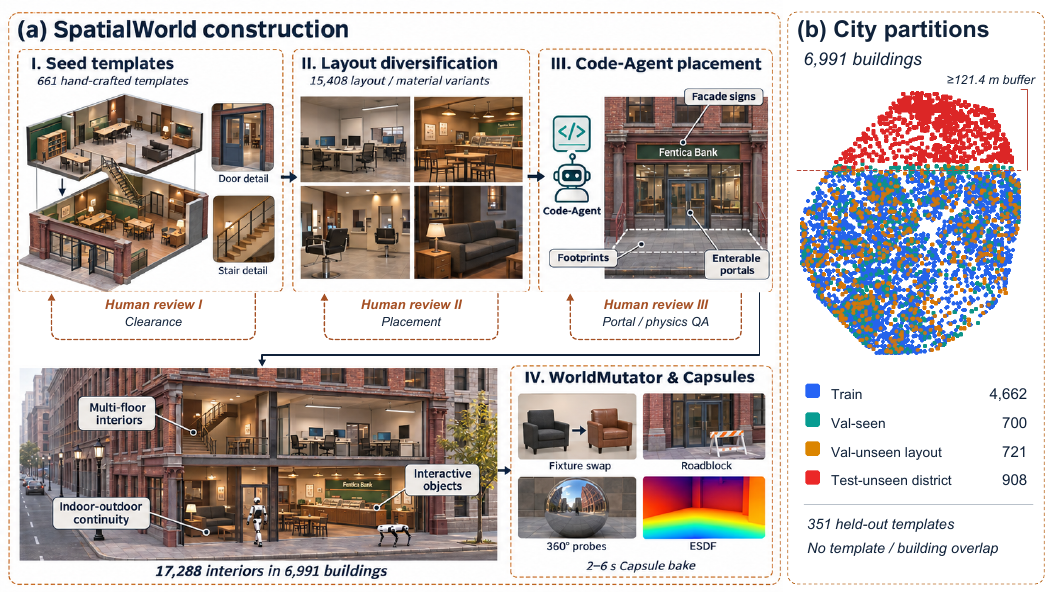}
  \caption{\textbf{\world{} construction pipeline and zero-leakage benchmark partition.}
  \emph{(a)} A four-stage human-in-the-loop generation pipeline scales designer-authored two-story room templates across an entire city while guaranteeing multi-robot doorway clearance, physically settled graspable objects, and sub-$100$\,ms runtime scene editing.
  \emph{(b)} A spatially buffered four-way city partition enforces strict zero overlap in buildings, room templates, and instruction prompts between training and evaluation splits.}
  \label{fig:map_pipeline}
\end{figure}

Because conventional graphics pipelines exhaust GPU memory when duplicating complex geometry across parallel rollouts, embodied simulators have historically split into isolated indoor rooms~\cite{nasiriany2024robocasa,mao2026robotagentbench} or hollow-facade urban maps~\cite{wu2025metaurban,simworld2025}.
Decoupling visual rendering into an $\mathcal{O}(1)$ shared pure-CUDA scene cache removes this memory barrier, making massive concurrent online learning feasible across an entire city-to-interior world where agents manipulate tabletop objects indoors, traverse doors and staircases, navigate streets, and fly through 3D airspace in one continuous coordinate frame.
We build and release \world{} in Unreal Engine~5.8.2 as this unified physical testbed (\cref{fig:map_pipeline}, \cref{fig:worlds}a).

\subsection{Human-in-the-Loop City-to-Interior Construction}
\label{sec:metropolis}

To guarantee physical validity for closed-loop contact and navigation at city scale, \world{} combines automated layout synthesis with three stages of human physical verification (\cref{fig:map_pipeline}a; full asset census in \cref{tab:app_census}, \cref{app:worlds}):

\compactparagraph{1) Designer Room Templates}
3D artists author $661$ modular two-story interior templates across $15$ commercial venue types (banks, retail boutiques, hotels, offices, cafes, and clinics), equipped with traversable staircases and six kinematic automatic-door mechanisms verified at $0.44$\,cm threshold clearance for humanoids, quadrupeds, and wheeled bases.

\compactparagraph{2) Parametric Layout \& Object Variation}
Approved templates expand into $15{,}408$ floorplan, material, and lighting variants populated from $446$ convex-hull graspable object types across $28$ categories, with human QA verifying unobstructed sightlines and settled surface contact.

\compactparagraph{3) Semantic Storefront Alignment}
An automated placement agent aligns street-level storefront signage and building footprints across $6{,}991$ urban buildings, carving $50{,}202$ enterable portals into $17{,}288$ two-story indoor venues populated with $2{,}069{,}744$ interactive rigid objects verified under $500$\,Hz contact simulation.

\compactparagraph{4) Dynamic Scene Editing \& Public Scene Suite}
For counterfactual robustness evaluation, \world{} supports $57\text{--}84.5$\,ms runtime structural edits (roadblocks, locked doors, fixture swaps via \texttt{WorldMutator}) with deterministic rollback.
Alongside \world{}, we release ready-to-run static scene caches (\texttt{SceneCapsule}) unifying all $72$ official Matterport3D R2R-CE buildings~\cite{chang2017matterport3d,krantz2020vlnce}, InternScenes~\cite{internscenes2025}, 3D skyscraper canyons, and $7$ official OpenFlyV2 urban districts~\cite{gao2025openfly,openflyv2_2026}.

\subsection{Multi-Embodiment Fleet \& \world{}-Bench}
\label{sec:embodiments}

Direct URDF/MJCF import unifies five robot embodiments within \world{} (\cref{fig:worlds}a): wheeled bases (TurtleBot3), stair-climbing quadrupeds (Unitree Go2), $29$-DoF humanoids (Unitree G1), fixed and mobile manipulators (9-DoF Panda and 12-DoF TidyBot+Panda with wrist RGB-D cameras), and 6-DoF AirSim quadrotors.
Over a strict four-way zero-leakage city partition---\texttt{Train}, \texttt{Val-Seen}, \texttt{Val-Unseen-Layout}, and spatially buffered \texttt{Test-Unseen-District} (\cref{fig:map_pipeline}b)---we package and release \world{}-Bench (\cref{tab:app_census}), an open $3{,}600$-episode bilingual task specification spanning Indoor R2R, Continuous Locomotion \& Grasping, Street VLN, 3D Aerial VLN, and Air--Ground Multi-Agent Search; \cref{sec:experiments} validates \ours{} across \world{} manipulation and cross-portal tasks alongside established community benchmarks (R2R-CE and OpenFlyV2) for direct comparison against published baselines.

\section{Experiments}
\label{sec:experiments}

Our experimental suite is organized to prove four core claims:
\emph{(1) Visual \& Physical Equivalence (\cref{sec:exp_fidelity}):} pure-CUDA register fusion matches native Unreal Engine~5.8.2 photorealistic appearance, 3D geometry, and $500$\,Hz contact dynamics closely enough for zero-shot sim-to-engine transfer;
\emph{(2) Unprecedented Concurrency \& $>200\times$ Acceleration (\cref{sec:exp_sys}):} decoupling physics from rendering in pure CUDA unlocks $65{,}535$ concurrent worlds and $1.01\text{M}$\,FPS on one GPU ($208{\times}\text{--}2{,}466{\times}$ over complex-scene simulators), $342{\times}$--$1{,}427{\times}$ cluster simulation speedups, $41.3{\times}$--$140.9{\times}$ faster online learning, and co-resident $6\text{B}$ WAM post-training on headless $80$\,GiB GPUs;
\emph{(3) Unified Ground Autonomy (\cref{sec:exp_manip_indoor}):} a single decoupled runtime trains frictional grasping, street-to-lobby legged locomotion, and 72-building R2R-CE with direct zero-shot live UE~5.8.2 deployment; and
\emph{(4) Billion-Parameter Aerial Post-Training (\cref{sec:exp_aerial}):} minutes of high-concurrency online flow and group RL eliminate compounding drift on official $1.10\text{B}$ OpenFlyV2 and turbulent 3D urban flight.

\subsection{Visual, Geometric \& Cross-Physics Equivalence}
\label{sec:exp_fidelity}

Head-to-head audits against live native UE~5.8.2 Vulkan and Chaos at identical 6-DoF poses (\cref{fig:worlds}b and \cref{tab:app_fidelity} in \cref{app:fidelity}) confirm zero-shot deployment fidelity across three axes.
First, depth-gated spherical probe intersection achieves $38.23$\,dB off-probe doorway PSNR ($0.9682$ SSIM) and $0.357$\,m kilometer-scale aerial depth MAE with zero floaters across glass, sky, and doorways.
Second, GPU signed-distance collision queries match native UE5 complex-mesh sweeps at $99.69\%$ indoor ($2$\,cm) and $99.77\%$ 3D aerial ($25$\,cm) agreement.
Third, articulated grasp trajectories align within $2.90$\,mm between MuJoCo and GPU-PhysX and $0.13\text{--}0.65$\,mm against $500$\,Hz localized UE5 co-simulation, enabling direct zero-shot policy deployment without visual adaptation or reward retuning.

\subsection{Single-GPU Concurrency, Cluster Scaling \& World-Action Models}
\label{sec:exp_sys}

\begingroup
\captionsetup{options=table}
\begin{table}[!tp]
  \caption{\textbf{Single-GPU memory--throughput frontier across embodied simulators.}
  Comparing per-environment memory footprint against peak camera throughput (left) and representative single-GPU benchmarks (right; full resolution sweep in \cref{tab:app_robolab_sweep}), \ours{} shifts photorealistic rendering into the sub-megabyte, $400\text{K--}1\text{M}$\,FPS regime across both articulated-robot ($128^2$) and ultra-concurrency ($80^2$) workloads.
  $^*$Published empty-stage RTX~4090 records~\cite{mittal2023orbit,tao2025maniskill3}; $^\dagger$Hydra RTX requires ray-tracing/display Vulkan pipelines absent on default compute-only A800 drivers; $^\S$single UE~5.8.2 process batching $16$ \texttt{SceneCapture2D} views inside \texttt{MP3D} ($405$\,FPS across $8$ views at $256^2$ on A800).}
  \label{tab:robolab_dual}
  \centering
  \begin{minipage}[c]{0.465\textwidth}
    \centering
    \includegraphics[width=\linewidth]{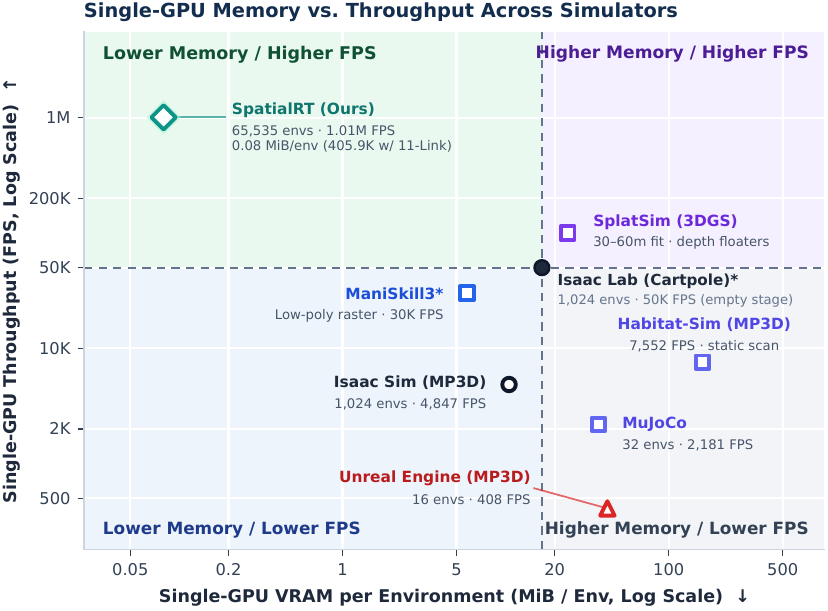}
  \end{minipage}\hfill
  \begin{minipage}[c]{0.52\textwidth}
    {\fontsize{7.85}{9.35}\selectfont\spatialrttablestyle
    \setlength{\tabcolsep}{2.2pt}
    \renewcommand{\arraystretch}{1.06}
    \begin{tabularx}{\linewidth}{@{}Xrrrr@{}}
      \toprule
      \sffamily\textbf{Method (Resolution)} & \sffamily\textbf{GPU} & \sffamily\textbf{Envs $\uparrow$} & \sffamily\textbf{MiB/env $\downarrow$} & \sffamily\textbf{FPS $\uparrow$} \\
      \midrule
      RoboLab~\citeyearpar{yang2026robolab} ($128^2$)$^\dagger$ & A800 & $0^\dagger$ & -- & $0^\dagger$ \\
      Unreal Engine~5.8.2 ($128^2$)$^\S$ & 4090 & $16$ & $42.1$ & $408$ \\
      MuJoCo~\citeyearpar{todorov2012mujoco} ($128^2$) & 4090 & $32$ & $37.1$ & $2{,}181$ \\
      Isaac Sim~\citeyearpar{mittal2023orbit} (MP3D, $128^2$) & 4090 & $1{,}024$ & $10.5$ & $4{,}847$ \\
      Habitat-Sim~\citeyearpar{savva2019habitat} ($128^2$) & 4090 & $4$ & $161.3$ & $7{,}552$ \\
      ManiSkill3~\citeyearpar{tao2025maniskill3} ($128^2$)$^*$ & 4090 & $1{,}024$ & $5.80$ & $30{,}000$ \\
      Isaac Lab~\citeyearpar{mittal2023orbit} (Cartpole, $80^2$)$^*$ & 4090 & $1{,}024$ & $16.7$ & $50{,}000$ \\
      SplatSim~\citeyearpar{qureshi2025splatsim} ($128^2$) & 4090 & $1{,}024$ & $24.0$ & $100{,}000$ \\
      \midrule
      \rowcolor{trhlsoft}
      \textbf{\ours{} + 11-Link ($128^2$)} & \textbf{A800} & $\mathbf{65{,}535}$ & $\mathbf{0.45}$ & $\mathbf{220{,}075}$ \\
      \rowcolor{trhlsoft}
      \textbf{\ours{} + 11-Link ($128^2$)} & \textbf{4090} & $\mathbf{8{,}192}$ & $\mathbf{0.48}$ & $\mathbf{405{,}913}$ \\
      \rowcolor{trmintbanner}
      \textbf{\ours{} Static ($80^2$)} & \textbf{A800} & $\mathbf{65{,}535}$ & $\mathbf{0.18}$ & $\mathbf{543{,}764}$ \\
      \rowcolor{trmintbanner}
      \textbf{\ours{} Static ($80^2$)} & \textbf{4090} & $\mathbf{65{,}535}$ & $\mathbf{0.08}$ & $\mathbf{1{,}007{,}072}$ \\
      \bottomrule
    \end{tabularx}}
  \end{minipage}
  \par\vspace{7pt}
  \begin{minipage}{\textwidth}
    \captionsetup{type=figure}
    \centering
    \includegraphics[width=\textwidth]{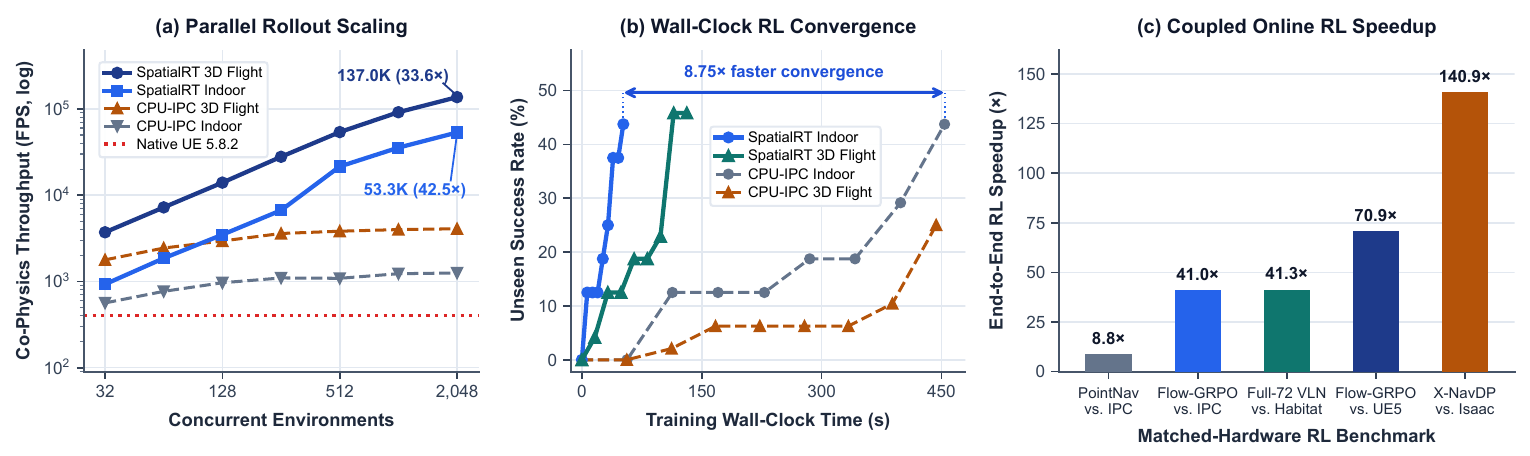}
    \caption{\textbf{Single-node ($8{\times}$A800) rollout scaling and wall-clock online RL acceleration under matched hardware.}
    \emph{(a)} Co-simulated camera throughput ($32\text{--}2{,}048$ envs) with live GPU physics versus CPU-IPC and $8$-instance full-city UE~5.8.2 ($405$\,FPS).
    \emph{(b)} Paired Iso-SR wall-clock policy convergence curves in indoor navigation and 3D flight.
    \emph{(c)} End-to-end coupled training speedups across embodied workloads.
    Eliminating the rendering bottleneck converts raw camera throughput directly into orders-of-magnitude faster closed-loop policy convergence.}
    \label{fig:scaling}
  \end{minipage}
\end{table}
\endgroup

\compactparagraph{Breaking the Single-GPU Visual Concurrency Wall}
Prior to \ours{}, enabling photorealistic cameras created a hard concurrency cliff: while GPU physics alone steps tens of thousands of state-only worlds, graphics-coupled simulators plateau at $16\text{--}1{,}024$ visual environments per GPU (\cref{tab:robolab_dual})---even on empty Cartpole stages ($50\text{K}$\,FPS), while inside complex \texttt{MP3D} indoor buildings on RTX~4090, native \texttt{Isaac Sim~6.2} (\texttt{Hydra RTX}) saturates at $4{,}847$\,FPS ($96.8\%$ of step time spent in rendering), \texttt{MuJoCo} at $2{,}181$\,FPS, and native UE~5.8.2 at $408$\,FPS.
By completely decoupling physics from graphics stacks and pinning one $\mathcal{O}(1)$ static scene cache in CUDA memory, \ours{} raises photorealistic visual simulation to state-only concurrency for the first time: on the exact same RTX~4090, \ours{} sustains $\mathbf{405{,}913}$\,\textbf{FPS} across $\mathbf{8{,}192}$ articulated $11$-link robot worlds ($128^2$, $\mathbf{0.48}$\,\textbf{MiB/env}---$\mathbf{83.7\times}$ faster than complex-scene \texttt{Isaac Sim}, $\mathbf{186\times}$ over \texttt{MuJoCo}, and $\mathbf{995\times}$ over native UE~5.8.2) and $\mathbf{1{,}007{,}072}$\,\textbf{FPS} across $\mathbf{65{,}535}$ static+ESDF environments ($80^2$, $\mathbf{0.08}$\,\textbf{MiB/env}---$\mathbf{208\times}$ over complex-scene \texttt{Isaac Sim}, $\mathbf{462\times}$ over \texttt{MuJoCo}, and $\mathbf{2{,}466\times}$ over UE~5.8.2 at $64\times$ higher concurrency).
On a single headless A800 GPU, attaching \ours{} in two lines to unmodified \texttt{NVlabs/RoboLab} inside a $20.2\text{M}$-triangle UE~5.8.2 mansion delivers $154{,}613$\,FPS across $2{,}048$ physics-coupled environments while shrinking rendering to just $0.86\%$ of step time, and scales standalone articulated-robot rendering to $65{,}535$ concurrent $128^2$ worlds ($220{,}075$\,FPS) and $40{,}960$ HD $256^2$ worlds on one $80$\,GiB card (\cref{tab:app_robolab_sweep}).

\begin{table}[!t]
  \caption{\textbf{Cluster memory efficiency, multi-GPU rollout throughput, and end-to-end online training speedup.}
  Benchmarked on an $8{\times}$A800-80GB node against each workload's native upstream simulator, \ours{} cuts per-GPU VRAM while delivering $>340\times$ photorealistic simulation speedups and up to $140.9\times$ faster coupled online learning ($^\S$eight full-city UE~5.8.2 instances, one per GPU at $50.6$\,FPS/GPU; $^\P$single-instance UE~5.8.2 peaks at $159$\,FPS/GPU and averages $157.6$\,FPS/GPU across $8$ concurrent instances).}
  \label{tab:throughput}
  \centering
  {\small\spatialrttablestyle
  \resizebox{\textwidth}{!}{%
  \begin{tabular}{llrrrr}
    \toprule
    \sffamily\textbf{RL Workload \& Policy} & \sffamily\textbf{Simulation Backend (GPUs)} & \sffamily\textbf{VRAM / GPU ($\downarrow$)} & \sffamily\textbf{Node Rollout FPS ($\uparrow$)} & \sffamily\textbf{Sim Speedup ($\uparrow$)} & \sffamily\textbf{Coupled Online Speedup ($\uparrow$)} \\
    \midrule
    \multirow{2}{*}{\textbf{OpenFlyV2 1.1B VLA (\texttt{AeroBrain-1B}~\citeyearpar{openflyv2_2026})}}
      & Native UE~5.8.2~\citeyearpar{openflyv2_2026} ($8{\times}$A800)$^\P$ & $18.40$\,GiB & $1{,}261$ ($158$/GPU) & $1.0\times$ ($1{,}709.9$\,s) & $1.0\times$ ($46.4$\,min E2E) \\
      & \textbf{\ours{} (Ours, $8{\times}$A800)} & \csoftb{3.48\,GiB} & \cbest{501,579} & \cbest{397.7$\times$ \normalfont($4.3$\,s)} & \csoftb{3.22$\times$ \normalfont($14.4$\,min E2E)} \\
    \midrule
    \multirow{2}{*}{\textbf{3D Urban Flight (\texttt{Flow-GRPO}~\citeyearpar{liu2025flowgrpo})}}
      & Native UE~5.8.2~\citeyearpar{gao2025openfly} ($8{\times}$A800)$^\S$ & $18.40$\,GiB & $405$ ($50.6$/GPU) & $1.0\times$ & $1.0\times$ ($340$\,SPS) \\
      & \textbf{\ours{} (Ours, $8{\times}$A800)} & \cbest{0.76\,GiB} & \csoftb{152,694} & \cbest{377.0$\times$} & \cbest{70.9$\times$ \normalfont($24{,}107$\,SPS)} \\
    \midrule
    \multirow{2}{*}{\textbf{Diffusion Nav RL (\texttt{X-NavDP}~\citeyearpar{xnavdp2025shail})}}
      & Isaac Sim Hydra~\citeyearpar{mittal2023orbit} ($8{\times}$RTX) & $16.80$\,GiB & $96$ & $1.0\times$ & $1.0\times$ ($35.5$\,SPS; $12.0$\,h) \\
      & \textbf{\ours{} (Ours, $8{\times}$A800)} & \cbest{1.15\,GiB} & \csoftb{136,950} & \cbest{1,426.6$\times$} & \cbest{140.9$\times$ \normalfont($5{,}002$\,SPS; $3.3$\,min)} \\
    \midrule
    \multirow{2}{*}{\textbf{Full-72 Building VLN (\texttt{R2R-CE}~\citeyearpar{krantz2020vlnce})}}
      & Habitat-Sim~\citeyearpar{savva2019habitat,krantz2020vlnce} ($4{\times}$GPU) & Scene-Switch & $46$ ($\sim 92$@$8{\times}$) & $1.0\times$ & $1.0\times$ ($48.0$\,h) \\
      & \textbf{\ours{} (Ours, $8{\times}$A800)} & \csoft{$14.55$\,GiB} & \csoftb{15,723} & \cbest{341.8$\times$ \normalfont($170.9\times$/GPU)} & \cbest{41.3$\times$ \normalfont($69.7$\,min)} \\
    \bottomrule
  \end{tabular}}}
\end{table}

\compactparagraph{Over $200\times$ Cluster Acceleration \& Online Learning Speedup}
On a single $8{\times}$A800 node, physics-coupled \ours{} rollouts scale across $32\text{--}2{,}048$ concurrent environments to $137.0\text{K}$\,FPS in 3D flight and $53.3\text{K}$\,FPS indoors (\cref{fig:scaling}a), while read-only static scene caches require zero inter-GPU scene synchronization to scale across six nodes ($48$ A800 GPUs) at $97.4\%$ weak efficiency to $892.7\text{K}$\,FPS ($\mathbf{378\times}$ over $48$-instance full-city UE~5.8.2 at $24\times$ lower VRAM/GPU) and $1.19\text{M}$\,Stream FPS across $61{,}440$ multi-camera views (\cref{app:sys}).
This throughput translates directly into dramatic wall-clock training gains (\cref{fig:scaling}b--c, \cref{tab:throughput}): \ours{} reaches target unseen navigation success $8.75\times$ faster indoor ($51.9$\,s vs.\ $453.9$\,s), accelerates coupled 3D \texttt{Flow-GRPO} by $\mathbf{70.9\times}$ over $8$-GPU UE5 ($\mathbf{377.0\times}$ simulation speedup), slashes online environment simulation for the $1.10\text{B}$ OpenFlyV2 \texttt{AeroBrain-1B} VLA from $1{,}709.9$\,s to $4.3$\,s ($\mathbf{397.7\times}$ simulation speedup at $501{,}579$\,FPS, cutting total $1.1\text{B}$ VLA post-training from $46.4$\,min to $14.4$\,min, $3.22\times$ E2E), accelerates $218\text{M}$-parameter \texttt{X-NavDP} coupled diffusion RL throughput by $\mathbf{140.9\times}$ ($5{,}002$ vs.\ $35.5$\,SPS, reaching target unseen success in $3.3$\,min vs.\ $12.0$\,h upstream schedule), and co-resides all $61$ R2R-CE training buildings simultaneously in $14.55$\,GiB/GPU ($\mathbf{341.8\times}$ over upstream Habitat-Sim, $170.9\times$ per-GPU normalized) to cut interactive DAgger training from $48.0$\,h to $69.7$\,min ($\mathbf{41.3\times}$).

\compactparagraph{Co-Resident $6\text{B}$ World-Action Model Post-Training}
Deploying $6\text{B}$-parameter world-action models---LingBot-VA ($5.8\text{B}$)~\cite{li2026lingbotva} and Fast-WAM ($6.02\text{B}$)~\cite{yuan2026fastwam}---closed-loop with $500$\,Hz frictional manipulation on headless $80$\,GiB A800 GPUs demonstrates two decisive systems advantages (\cref{tab:app_wam_amdahl}, \cref{app:sys}).
First, eliminating $6\text{--}10$\,GiB host graphics contexts allows $6\text{B}$ model weights, optimizer states, and $256$ parallel $20.2\text{M}$-triangle photorealistic UE~5.8.2 environments to execute \emph{in the exact same process} on headless datacenter cards without cross-machine WebSocket streaming.
Second, during online action-chunked post-training where \texttt{Fast-WAM} collects $18\text{--}64$ dual-camera ground-truth rollout views per $32$-step chunk for joint video flow-matching and action optimization, \ours{} accelerates multi-frame rendering by $\mathbf{4.3{\times}}$--$\mathbf{5.6{\times}}$ and reclaims graphics VRAM for larger per-GPU batch concurrency---boosting batched WAM rollout throughput by $\mathbf{2.44\times}$ ($7{,}319$\,steps/s) and system-level coupled gradient updates by $\mathbf{3.29\times}$ ($418.1$\,SPS) while upgrading bare-mesh EGL observations to photorealistic UE~5.8.2 appearance.

\subsection{Unified Manipulation, Locomotion \& Multi-Building VLN}
\label{sec:exp_manip_indoor}

\begin{table}[!t]
  \caption{\textbf{Unified ground manipulation, locomotion, and full-scale R2R-CE navigation results.}
  Policies trained in \ours{} across frictional grasping, street-to-lobby legged locomotion, and 72-building visual-language navigation transfer zero-shot into live native Unreal Engine~5.8.2 ($^\ddagger$live UE~5.8.2 Vulkan visual observations paired with localized $500$\,Hz PhysX/MuJoCo contact co-simulation; locomotion and VLN use native UE~5.8.2 Vulkan + Chaos).}
  \label{tab:indoor}
  \centering
  {\small\spatialrttablestyle
  \resizebox{\textwidth}{!}{%
  \begin{tabular}{lllcccc}
    \toprule
    \sffamily\textbf{Domain} & \sffamily\textbf{Representative Task \& Policy} & \sffamily\textbf{Embodiment} & \sffamily\textbf{Rollout FPS ($\uparrow$)} & \sffamily\textbf{Train Time ($\downarrow$)} & \sffamily\textbf{Val-Unseen SPL / SR ($\uparrow$)} & \sffamily\textbf{Live UE~5.8.2 SR ($\uparrow$)} \\
    \midrule
    \multirow{2}{*}{\textbf{Manipulation}}
      & Frictional Mug Grasp (PPO~\citeyearpar{schulman2017ppo}) & 9-DoF Panda & $136{,}622$ & \csoft{$6.4$\,min} & \cshade{$75.0\%$ SR} & \cbest{75.0\%$^\ddagger$} \\
      & Mobile Pick-Drive-Place & 12-DoF TidyBot+Panda~\citeyearpar{wu2023tidybot} & -- & Zero-Shot & \cshade{$100.0\%$ SR} & \cbest{100.0\%$^\ddagger$} \\
    \midrule
    \multirow{2}{*}{\textbf{Locomotion}}
      & Street-to-Lobby Auto-Door (PPO~\citeyearpar{rudin2022leggedgym}) & Unitree Go2 & \cbest{971,700} & \cbest{2.8\,min} & \cshade{$97.2\%$ SR} & \cbest{75.0\%} \\
      & Indoor Obstacle Nav (NavRL~\citeyearpar{xu2025navrl}) & Mobile Base & $53{,}336$ & \csoft{$3.4$\,min} & \cshade{$47.9\%$ SR} & \csoftb{43.8\%} \\
    \midrule
    \multirow{2}{*}{\textbf{Full-72 VLN}}
      & Habitat \texttt{CMA}~\citeyearpar{krantz2020vlnce} & Pure R2R~\citeyearpar{anderson2018r2r} ($10{,}819$ instr.) & $46$ & $48.0$\,h & $0.220$ SPL ($24.0\%$) & -- \\
      & \textbf{\ours{} \texttt{CMA+PM} (Ours)} & \textbf{Pure R2R~\citeyearpar{anderson2018r2r} ($10{,}819$ instr.)} & \csoftb{15,723} & \cbest{69.7\,min} & \cshade{\textbf{0.222 SPL} ($23.9\%$)} & \cbest{28.4\% \normalfont($0.255$ SPL)} \\
    \bottomrule
  \end{tabular}}}
\end{table}

\cref{tab:indoor} and \cref{fig:zeroshot}a,c (with seven navigation architectures detailed in \cref{tab:app_indoor_7models}) prove that one physics-decoupled runtime spans contact-rich manipulation, cross-boundary locomotion, and multi-building language navigation with direct zero-shot live UE~5.8.2 transfer.
Without virtual grip welds, PPO across $8{,}192$ GPU-PhysX~5 worlds learns 17-hull frictional mug grasping in $6.4$\,min at $75.0\%$ zero-shot live-UE~5.8.2 SR, while 12-DoF \texttt{TidyBot+Panda} achieves $100\%$ closed-loop mobile pick-drive-place completion inside \world{} interiors.
For street-to-interior locomotion, $971.7\text{K}$\,FPS rollouts across $65{,}536$ parallel worlds ($8{,}192$/GPU across $8$ A800s) train a Unitree Go2 quadruped in just $2.8$\,min to traverse automatic storefront doors at $75.0\%$ live-UE~5.8.2 SR ($3\times$ blind locomotion).

\compactparagraph{Full-Scale 72-Building Online-DAgger R2R-CE}
Eliminating Habitat's disk-bound building swaps by holding all $61$ training houses concurrently in shared GPU memory compresses online interactive DAgger~\cite{ross2011dagger,krantz2020vlnce} across the full $72$-building Matterport3D R2R-CE benchmark ($20.24\text{M}$ triangles, $10{,}819$ pure-R2R instructions) by $\mathbf{41.3\times}$, from $48.0$\,h down to $\mathbf{69.7}$\,\textbf{min} (\cref{tab:indoor}).
Under identical pure-R2R supervision across all $1{,}839$ \texttt{Val-Unseen} episodes, \ours{} improves path efficiency over pure-R2R Habitat \texttt{CMA} ($\mathbf{0.222}$ vs.\ $0.220$ SPL at $23.9\%$ vs.\ $24.0\%$ SR) while attaining $1.53$\,m lower navigation error ($6.07$\,m vs.\ $7.60$\,m) than $155\text{K}$-EnvDrop-augmented \texttt{CMA+PM+DA+Aug}~\cite{krantz2020vlnce}, and transfers zero-shot into live native UE~5.8.2 Vulkan + Chaos across $88$ stratified episodes ($8$ per building across \emph{all $11/11$ held-out unseen houses}) at $\mathbf{28.4\%}$\,\textbf{SR} ($25/88$), $37.5\%$ OSR, and $0.255$ SPL (\cref{tab:full72_houses}, \cref{app:r2r}).

\subsection{3D Urban Canyons \& Official OpenFlyV2 Post-Training}
\label{sec:exp_aerial}

\begin{table}[!t]
  \caption{\textbf{Zero-shot live native UE~5.8.2 flight evaluation across official $1.10\text{B}$ OpenFlyV2 (\texttt{AeroBrain-1B}), strict-horizon Aerial-VLN, and turbulent 3D canyons.}
  On all $100$ official OpenFlyV2 tasks, unmodified \texttt{AeroBrain-1B} attains $73.0\%$ SR ($0.722$ SPL) in live UE~5.8.2 and $76.0\%$ SR ($0.754$ SPL) in \ours{}; just $10.8$\,min of online Flow-GRPO in \ours{} boosts held-out unseen live-UE~5.8.2 arrival from $68.0\%$ to $80.0\%$ with $0.0\%$ collisions.}
  \label{tab:aerial}
  \centering
  {\small\spatialrttablestyle
  \resizebox{\textwidth}{!}{%
  \begin{tabular}{lllcccc}
    \toprule
    & & & \multicolumn{4}{c}{\cellcolor{trhlsoft}\sffamily\textbf{Zero-Shot Live Native UE~5.8.2 (Unseen Split)}} \\
    \cmidrule(lr){4-7}
    \sffamily\textbf{Benchmark} & \sffamily\textbf{Representative Policy} & \sffamily\textbf{Training Paradigm} & \sffamily\textbf{Unseen SR ($\uparrow$)} & \sffamily\textbf{Unseen OSR ($\uparrow$)} & \sffamily\textbf{Unseen SPL ($\uparrow$)} & \sffamily\textbf{Collision ($\downarrow$)} \\
    \midrule
    \multirow{2}{*}{\textbf{OpenFlyV2 ($25$\,m)}}
      & \texttt{AeroBrain-1B}~\citeyearpar{openflyv2_2026} (Pretrained) & Offline SFT ($1.10\text{B}$ VLA) & $68.0\%$ & $76.0\%$ & $0.680$ & $4.0\%$ \\
      & \textbf{\texttt{AeroBrain-1B}~\citeyearpar{openflyv2_2026} + \ours{} (Ours)} & \textbf{Online Flow-GRPO~\citeyearpar{liu2025flowgrpo} ($10.8$\,min)} & \cbest{80.0\%} & \cbest{88.0\%} & \cbest{0.800} & \cbest{0.0\%} \\
    \midrule
    \multirow{4}{*}{\textbf{Aerial-VLN ($5$\,m)}}
      & OpenFlyV2-SFT~\citeyearpar{openflyv2_2026} & Offline Flow SFT & $0.0\%$ & $0.0\%$ & $0.000$ & $100.0\%$ \\
      & \textbf{OpenFlyV2~\citeyearpar{openflyv2_2026} + \ours{} (Ours)} & \textbf{Online EG-FPO~\citeyearpar{openflyv2_2026}} & \csoft{\ul{$20.8\%$}} & \csoft{\ul{$25.0\%$}} & \csoft{\ul{$0.205$}} & \cbest{12.5\%} \\
      & OpenVLN-IL~\citeyearpar{wang2024traveluav} & Offline Imitation & $4.2\%$ & $8.3\%$ & $0.042$ & $91.7\%$ \\
      & \textbf{OpenVLN~\citeyearpar{wang2024traveluav} + \ours{} (Ours)} & \textbf{Online Group GRPO~\citeyearpar{shao2024deepseekmath}} & \cbest{37.5\%} & \cbest{41.7\%} & \cbest{0.362} & \csoft{\ul{$20.8\%$}} \\
    \midrule
    \multirow{4}{*}{\textbf{3D Canyons}}
      & OpenFly-IL~\citeyearpar{gao2025openfly} & Offline Imitation & $56.3\%$ & -- & $0.556$ & $43.8\%$ \\
      & \textbf{OpenFly-IL~\citeyearpar{gao2025openfly} + \ours{} (Ours)} & \textbf{Online PPO~\citeyearpar{schulman2017ppo}} & \csoft{$75.0\%$} & -- & \csoft{$0.750$} & $25.0\%$ \\
      & X-NavDP-3D~\citeyearpar{xnavdp2025shail} & 3D Diffusion + RL & \csoftb{\ul{87.5\%}} & -- & \csoftb{\ul{0.866}} & \csoft{\ul{$12.5\%$}} \\
      & \textbf{NavRL~\citeyearpar{xu2025navrl} + \ours{} (Ours)} & \textbf{Safety-Critic PPO~\citeyearpar{xu2025navrl}} & \cbest{93.8\%} & -- & \cbest{0.912} & \cbest{0.0\%} \\
    \bottomrule
  \end{tabular}}}
\end{table}

Finally, \cref{tab:aerial} and \cref{fig:zeroshot}b,d (complete $590$-flight breakdown in \cref{tab:app_aerial_full}, \cref{app:aerial}) prove that minutes of high-concurrency online RL in \ours{} overcome offline imitation drift in live native UE~5.8.2 flight without privileged goal coordinates.
On all $100$ official OpenFlyV2~\cite{openflyv2_2026} urban tasks, unmodified $1.10\text{B}$ \texttt{AeroBrain-1B} demonstrates tight cross-engine parity ($76.0\%$ SR / $0.754$ SPL in \ours{} vs.\ $73.0\%$ SR / $0.722$ SPL in live UE~5.8.2); just $\mathbf{10.8}$\,\textbf{min} of active online Flow-GRPO ($14.4$\,min total wall-clock including one-time VLM prefix caching) across the zero-leakage ($\ge 717.8$\,m East--West) split on $8$ A800 GPUs lifts held-out \texttt{Unseen-East} ($N{=}25$) live-UE~5.8.2 arrival from $68.0\%$ to $\mathbf{80.0\%}$ ($+12.0$\,pp; $88.0\%$ OSR, $0.800$ SPL) while eliminating unseen collisions ($\mathbf{0.0\%}$).
Under stricter $5$\,m seven-district horizons ($N{=}24$ unseen live flights per policy) where offline SFT drifts into $100\%$ facade collisions, online EG-FPO slashes collisions by $87.5$\,pp to $12.5\%$ ($20.8\%$ unseen SR) and group-rollout GRPO boosts OpenVLN unseen arrival nearly ninefold ($4.2\% \rightarrow \mathbf{37.5\%}$).
Across $>4.0$\,km turbulent 3D skyscraper canyons ($5.5$\,m/s gusts and intruder UAVs; $N{=}16$ unseen live flights per policy), online PPO lifts OpenFly-IL unseen arrival from $56.3\%$ to $75.0\%$ while safety-critic \texttt{NavRL} achieves $\mathbf{93.8\%}$ collision-free unseen flight ($\mathbf{0.0\%}$ collisions).

\section{Discussion and Conclusion}
\label{sec:conclusion}

\compactparagraph{A General Tensor Foundation for Online Embodied Intelligence}
Because \ours{} decouples observation synthesis from host physics and graphics engines into an in-place CUDA tensor operator, its acceleration applies across every closed-loop learning paradigm---spanning large-batch PPO, group and flow VLA post-training (GRPO, Flow-GRPO, EG-FPO), interactive expert imitation (DAgger), privileged-to-visual student distillation, sub-millisecond visual model-predictive rollouts, and co-resident post-training of $6\text{B}$-parameter world-action models~\cite{li2026lingbotva,yuan2026fastwam} on headless $80$\,GiB compute clusters.

\compactparagraph{Architectural Scope \& Design Tradeoffs}
\ours{} achieves sub-megabyte $\mathcal{O}(1)$ scaling through a deliberate architectural specialization: static background geometry and global illumination are baked once and shared across parallel rollouts, while moving robot links, doors, grasped objects, and peer agents are rasterized dynamically on-chip from rigid and articulated pose tensors.
Consequently, layout diversification operates across pooled multi-scene caches (e.g., co-residing $61$ distinct buildings in $14.55$\,GiB VRAM) and dynamic rigid actors rather than per-step background relighting, while tasks governed by continuum fluid/cloth deformation or sub-centimeter specular caustics remain suited to per-ray solvers or localized test-time co-simulation.

\compactparagraph{Conclusion}
We presented \ours{} paired with \world{}, completely decoupling physics engines from visual rendering inside a standalone pure-CUDA operator and uniting urban airspace, streets, and $17{,}288$ enterable two-story interiors within one continuous world.
With a two-line Python drop-in across mainstream simulators, \ours{} breaks the visual concurrency wall---reaching $65{,}535$ parallel photorealistic environments ($0.08$\,MiB/env) and $1.01\text{M}$\,FPS on a single GPU ($208{\times}\text{--}2{,}466{\times}$ over complex-scene simulators), delivering $342{\times}$--$1{,}427{\times}$ cluster simulation acceleration and $41.3{\times}$--$140.9{\times}$ faster end-to-end online training, and transferring policies across manipulation, legged doorway traversal, 72-building VLN, and $1.10\text{B}$ urban flight zero-shot into live native Unreal Engine~5.8.2.

\bibliography{references}

\clearpage
\appendix
\crefalias{section}{appendix}
\section{\ours{} CUDA Operator, Multi-Agent Visibility \& 2-Line SDK Details}
\label{app:cuda}

\begin{algorithm}[!ht]
  \caption{\ours{} Physics-Decoupled 4-Kernel Pure-CUDA Operator ($B = N \times K$ Views)}
  \label{alg:spatialrt}
  {\small
\begin{algorithmic}[1]
  \STATE \textbf{Shared GPU Scene Cache:} Probes $\{\mathcal{P}_k\}_{k=1}^M$; Exact-EDT ESDF $\Phi(\mathbf{x})$; link \& peer-agent meshes $\{\mathcal{M}_\ell\}_{\ell=1}^L$.
  \STATE \textbf{Input:} Actions $\mathbf{u}^{(t)} \in \mathbb{R}^{N \times K \times d_u}$ across $N$ worlds $\times$ $K$ agents.
  \STATE $\mathbf{T}^{(t+1)}, \mathbf{c}_{\mathrm{phys}} \leftarrow \textsc{StepDecoupledPhysics}\big(\mathbf{u}^{(t)};\, \Phi(\mathbf{x})\big)$
  \STATE \textsc{k\_build\_cameras}$\big(\mathbf{T}_{\mathrm{cam}}^{(t+1)},\, e{=}\lfloor b/K \rfloor\big)$ \hfill $\triangleright$ \texttt{sincosf} basis
  \STATE \textsc{k\_project\_and\_shade\_verts}$\big(\mathbf{T}_{e,\ell}^{(t+1)}\big)$; \; \textsc{k\_bin\_triangles}
  \FORALL{camera $b \in \{1,\dots,N{\cdot}K\}$ and $16{\times}16$ tile $\mathcal{T}_{p,q}$ \textbf{in parallel}}
    \STATE \textbf{if} \texttt{threadIdx==0}: Broadcast Top-3 unoccluded probes ($d \le \mathbf{D}_k^{\mathrm{rad}}{+}12$\,cm) via \texttt{\_\_shared\_\_}
    \FORALL{pixel $(u,v) \in \mathcal{T}_{p,q}$ \textbf{in registers}}
      \STATE 5-step spherical intersect $\Delta_{k_j}(s^*){=}0$ ($85$\,cm depth gate) $\rightarrow (\mathbf{I}_s, Z_s)$ via \eqref{eq:probe_blend}
      \STATE Test peer/link \texttt{SharedTri[32]} $1/z$: $Z^*{=}\min(Z_s, Z_d)$ \& soft shadow $\sigma$ \eqref{eq:z_fuse}
      \STATE Single coalesced \texttt{FP16} flush $(\mathbf{I}^*, Z^*)$ to \texttt{tensor.data\_ptr()}
    \ENDFOR
  \ENDFOR
  \STATE \textbf{return} $\mathbf{O}^{(t+1)} \in \mathbb{R}^{N \times K \times C \times H \times W}$, rewards $\mathbf{r}^{(t)}$
\end{algorithmic}}
\end{algorithm}

\compactparagraph{Four-Kernel Pure-CUDA Pipeline}
\ours{} (\cref{alg:spatialrt}) compiles into a standalone $405$\,KiB shared library (\texttt{libspatialrt\_cuda\_sm80.so} for Ampere \texttt{sm\_80} and \texttt{sm\_89} for Ada Lovelace) with zero OpenGL, Vulkan, DirectX, Omniverse Hydra, or Xorg linkage.
First, \texttt{k\_build\_cameras} uses hardware \texttt{sincosf} to construct UE~5.8.2-aligned 16-byte-aligned ($80$-byte) camera bases across monocular, $12$\,cm stereo, or four-camera $360^\circ$ surround rigs, mapping camera index $b \in \{0,\dots,N{\cdot}K{-}1\}$ to world index $e = \lfloor b / K \rfloor$.
Second, \texttt{k\_project\_and\_shade\_verts} transforms articulated robot links, grasped objects, and the $K{-}1$ peer agents $\mathbf{T}_{e,\ell}^{(t)}$ under dual-light hemisphere PBR shading and ACES filmic tonemapping.
Third, \texttt{k\_bin\_triangles} frustum-culls and atomically bins dynamic triangles into $16 \times 16$ screen-space tiles (\texttt{MAX\_TILE\_TRIS}$=4{,}096$); up to $65{,}535$ static worlds and $8{,}192$ articulated-robot worlds execute in a single zero-slice CUDA launch, while ultra-large HD batches ($40{,}960 \times 256^2$) stream-chunk automatically within free-VRAM and \texttt{gridDim.y}$\le 65{,}535$ hardware limits.
Fourth, \texttt{k\_raster\_lightfield\_tiles} fuses static probe sampling and dynamic triangle rasterization entirely in GPU registers without intermediate HBM traffic.
Inside each $16 \times 16$ thread block, \texttt{Thread 0} evaluates probe radial depth visibility---penalizing occluded probes where camera distance exceeds $\mathbf{D}_k^{\text{rad}} + 12$\,cm---and broadcasts the Top-3 unoccluded probe indices $\{k_1, k_2, k_3\}$ via \texttt{\_\_shared\_\_} memory, eliminating $256\times$ redundant global lookups.
Each pixel thread $(u,v)$ then solves a 5-step unrolled fixed-point spherical depth intersection $\Delta_{k_j}(s^*) = \|\mathbf{r}_{u,v}(s^*) - \mathbf{p}_{k_j}\|_2 - \mathbf{D}_{k_j}^{\text{rad}}(\bm{\omega}_j^*) = 0$ with $85$\,cm edge-preserving depth-jump gating, blends static appearance via \eqref{eq:probe_blend} using transcendental-free rational distance and normalized relative-residual weights $w_j = \alpha_j \big[(6 + 0.035\,d_j^2)(1 + 42\,\varepsilon_{k_j}^2)\big]^{-1}$ (with $d_j = \|\mathbf{p}_e^{(t)} - \mathbf{p}_{k_j}\|_2$ in cm, $\varepsilon_{k_j} = |\Delta_{k_j}(s^*)| / \max(\min(r_{\text{act}}, r_{\text{prb}}),\, 40\text{\,cm})$, and $\alpha_j \in \{1, 1, 0.25\}$), tests register depth $Z_s$ against on-chip \texttt{SharedTri[32]} $1/z$ dynamic triangles \eqref{eq:z_fuse}, applies contact soft-shadow attenuation $\sigma \in [0.35, 1]$, and performs one coalesced \texttt{FP16} RGB-D write to PyTorch \texttt{tensor.data\_ptr()}.
While UE~5.8.2 capsules store Exact-EDT signed distance fields, our standalone headless CUDA mesh baker compiles URDF/OBJ or procedural meshes into $M$ six-face sRGB-D probes and outward-normal-oriented signed distance fields ($2$\,cm indoor, $25$\,cm 3D aerial) directly on A800 GPUs in $2\text{--}6$\,s.

\compactparagraph{Two-Line RoboLab Drop-In \& Multi-Agent Physics}
Unmodified RoboLab (Isaac Lab~2.2/3.0) tasks attach via two lightweight Python adapter calls:\hfill\break
{\small\texttt{cams = strip\_rtx\_cameras\_from\_env\_cfg(env\_cfg)}} and {\small\texttt{attach\_spatialrt\_to\_robolab\_env(env, extracted\_cams=cams)}} (also aliased as \texttt{strip\_hydra\_cameras\_from\_env\_cfg}).
The first call strips Omniverse Hydra SceneDB sensor allocation before environment instantiation.
This saves $6\text{--}10$\,GiB of VRAM, bypasses Vulkan display-stack setup and compute-only driver rejections (\texttt{VK\_ERROR\_INCOMPATIBLE\_DRIVER}) on headless A100/A800/H100/H800 cluster nodes, and prevents Omniverse Hydra scene-database plugin \texttt{SIGSEGV} faults observed in Isaac Sim~4.5/5.1 on Linux R595 ($595.99.02$ / CUDA~$13.2$) drivers on RTX~4090.
The second call extracts watertight articulated and YCB rigid-body meshes from \texttt{omni.usd}, binds a prebaked $20.2\text{M}$-triangle UE~5.8.2 Mansion scene cache via a single-argument override, and populates \texttt{env.scene.sensors[...].data.output} in-place without modifying \texttt{rsl\_rl} or \texttt{skrl}.
For multi-agent workloads ($\mathbf{O} \in \mathbb{R}^{N \times K \times C \times H \times W}$), co-habiting agents in world $e$ share GPU-PhysX~5 or MuJoCo~3.12 collision group $e$ (isolated across $e \neq e'$) or sub-$0.05$\,ms $(N,K,K)$ AirSim collision and aerodynamic downwash tensors, sustaining $40\text{K--}51\text{K}$ four-agent world steps/s on a single A800 GPU ($204{,}544$\,FPS at $1.41$\,GiB).

\section{\world{} Census, Human-in-the-Loop QA \& Benchmark Matrix}
\label{app:worlds}

\cref{tab:app_census} summarizes the physical asset census of \world{} and the four-way zero-leakage split of \world{}-Bench.
Alongside \world{}, our public scene suite ships standardized \texttt{.npz} static scene caches for all $72$ official Matterport3D R2R-CE buildings ($61$ training and $11$ unseen validation houses; $20.24\text{M}$ triangles across $46$ multi-story 2--4F buildings, $10{,}287$ UE~5.8.2 probes baked at $2.18$\,s/house into $2.06$\,GiB on disk, co-residing all $61$ training houses simultaneously in $14.55$\,GiB VRAM/GPU).
The suite further includes InternScenes-Home, $5$ skyscraper 3D flight canyons ($>4.0$\,km unseen split), and $7$ official OpenFly/OpenFlyV2 urban districts ($282$ reference trajectories, $\ge 2.19$\,km east--west spatial split).
Across our five robot embodiments, direct URDF/MJCF import completes in $0.14\text{--}0.39$\,s, persistent live UE~5.8.2 \texttt{reset()} executes in $0.12$\,s, Unitree G1 sustains $500$\,Hz bipedal walking, and AirSim cascade flight control maintains centimeter-level hover tracking under $5.5$\,m/s turbulent gusts.

\begin{table}[H]
  \caption{\textbf{\world{} physical asset census and \world{}-Bench zero-leakage episode partition.}
  Top: human-verified UE~5.8.2 city-to-interior asset layers (\cref{fig:map_pipeline}a).
  Bottom: four-way zero-leakage episode split (\texttt{Train}, \texttt{Val-Seen}, \texttt{Val-Unseen} layout, and spatially buffered \texttt{Test-District}; \cref{fig:map_pipeline}b).}
  \label{tab:app_census}
  \centering
  {\small\spatialrttablestyle
  \resizebox{\textwidth}{!}{%
  \begin{tabular}{lllr}
    \toprule
    \sffamily\textbf{Layer} & \sffamily\textbf{Asset Category} & \sffamily\textbf{Construction \& Physical Quality-Assurance Stage} & \sffamily\textbf{Verified Count} \\
    \midrule
    \multirow{5}{*}{\textbf{Architecture}}
      & Designer Room Templates & Hand-crafted two-story interior templates (\emph{Human Review~I}) & $661$ \\
      & Parametric Layout Variants & Floorplan, material, and lighting variants (\emph{Human Review~II}) & $15{,}408$ \\
      & Enterable Two-Story Buildings & City-wide footprint \& portal verification (\emph{Human Review~III}) & \csoftb{6,991} \\
      & Enterable Indoor Venues & Semantic storefront \& portal placement across $15$ venue types & \cbest{17,288} \\
      & Automatic Doors & Six kinematic door mechanisms ($0.44$\,cm threshold clearance) & \csoftb{50,202} \\
    \midrule
    \multirow{3}{*}{\textbf{Interactive}}
      & Tabletop Objects & Surface-snapped props verified under UE5 Chaos contact settling & $362{,}265$ \\
      & Graspable Shelf Objects & Convex-hull movable items ($446$ object meshes across $28$ categories) & \csoftb{1,707,479} \\
      & \textbf{Total Interactive Objects} & \textbf{Graspable shelf objects + surface-snapped tabletop items} & \cbest{2,069,744} \\
    \bottomrule
  \end{tabular}}
  \par\vspace{4pt}
  \begin{tabularx}{\textwidth}{Xrrrrr}
    \toprule
    \sffamily\textbf{\world{}-Bench Evaluation Track} & \sffamily\textbf{Train} & \sffamily\textbf{Val-Seen} & \sffamily\textbf{Val-Unseen} & \sffamily\textbf{Test-District} & \sffamily\textbf{Total} \\
    \midrule
    Indoor R2R \& Two-Story Stairs & $540$ & $110$ & \cshade{$120$} & \csoft{$130$} & $900$ \\
    Continuous Locomotion \& Tabletop Grasping & $480$ & $100$ & \cshade{$105$} & \csoft{$115$} & $800$ \\
    Urban Street Signage Navigation \& Detour & $360$ & $75$ & \cshade{$80$} & \csoft{$85$} & $600$ \\
    3D Aerial Facade VLN \& Gust Hover & $300$ & $65$ & \cshade{$65$} & \csoft{$70$} & $500$ \\
    Air--Ground Multi-Agent Search & $480$ & $90$ & \cshade{$110$} & \csoft{$120$} & $800$ \\
    \midrule
    \textbf{Total Episodes} & $\mathbf{2{,}160}$ & $\mathbf{440}$ & \cshade{$\mathbf{480}$} & \cbest{520} & \cbest{3,600} \\
    \bottomrule
  \end{tabularx}}
\end{table}

\section{Visual, Geometric \& Cross-Physics Equivalence Details}
\label{app:fidelity}

\begin{figure}[H]
  \centering
  \includegraphics[width=\textwidth,trim=2.0bp 1.0bp 1.5bp 1.8bp,clip]{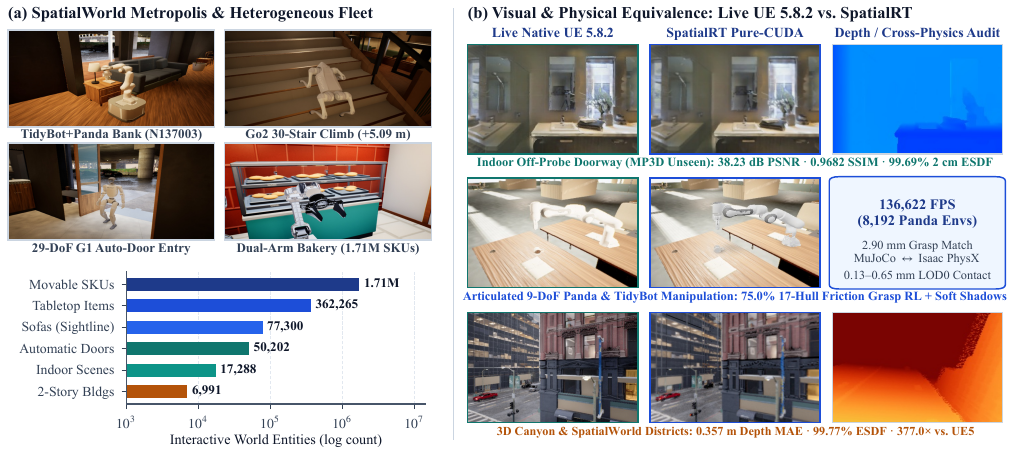}
  \caption{\textbf{\world{} multi-embodiment scenes and visual--physical equivalence against live native UE~5.8.2.}
  \emph{(a)} Representative indoor--outdoor workspaces, multi-robot embodiments, and interactive object categories in \world{}.
  \emph{(b)} Side-by-side comparisons at identical 6-DoF poses verify that \ours{} closely matches native UE~5.8.2 Vulkan appearance, signed-distance geometry, and frictional grasp dynamics across unseen doorways, tabletop manipulation, and 3D urban canyons.}
  \label{fig:worlds}
\end{figure}

\cref{fig:worlds} and \cref{tab:app_fidelity} present our visual, geometric, and multi-physics equivalence audits comparing \ours{} head-to-head against live native UE~5.8.2 at identical 6-DoF poses.

\begin{table}[H]
  \caption{\textbf{Visual, geometric, and cross-physics equivalence audits against live native UE~5.8.2.}
  Across held-out off-probe views, kilometer-scale 3D corridors, and $500$\,Hz contact trajectories, \ours{} maintains high visual and physical fidelity without geometric floaters.}
  \label{tab:app_fidelity}
  \centering
  {\small\spatialrttablestyle
  \resizebox{\textwidth}{!}{%
  \begin{tabular}{lllc}
    \toprule
    \sffamily\textbf{Category} & \sffamily\textbf{Audit Metric} & \sffamily\textbf{Evaluation Scope} & \sffamily\textbf{Measured Fidelity} \\
    \midrule
    \multirow{4}{*}{\textbf{Visual}}
      & Off-Probe Doorway RGB & $80$ unseen doorway turns across $5$ buildings & \cbest{38.23\,dB / 0.9682 SSIM} \\
      & Per-Building PSNR Range & Min--Max across held-out indoor buildings & \csoft{$28.82\text{--}48.11$\,dB ($0$ floaters)} \\
      & Urban Corridor Off-Probe RGB & $63$ OpenFlyV2~\citeyearpar{openflyv2_2026} urban flight corridors & \csoft{$25.55$\,dB / $0.854$ SSIM} \\
      & 3D Canyon Metric Depth Error & Kilometer-scale banked aerial corridors & \csoftb{0.357\,m MAE} \\
    \midrule
    \multirow{2}{*}{\textbf{Geometry}}
      & Indoor $2$\,cm Collision Match & $50{,}000$ swept collision queries vs.\ UE~5.8.2 Chaos & \cbest{99.69\%} \\
      & Aerial $25$\,cm Collision Match & $50{,}000$ 3D swept queries vs.\ UE~5.8.2 Chaos & \cbest{99.77\%} \\
    \midrule
    \multirow{3}{*}{\textbf{Dynamics}}
      & $500$\,Hz Contact Co-Sim Error & UE~5.8.2 Chaos vs.\ GPU-PhysX~5 / MuJoCo~3.12 & \csoftb{0.13--0.65\,mm} \\
      & Cross-Physics Grasp Match & 9-DoF Panda grasp trajectories (MuJoCo vs.\ PhysX) & \csoftb{2.90\,mm} \\
      & Dynamic Scene-Edit Reset & $57\text{--}84.5$\,ms obstacle edit + deterministic reset & \cbest{99.9982\%} \\
    \bottomrule
  \end{tabular}}}
\end{table}

\section{Dual-Platform Sweeps, Cluster Protocol \& $6\text{B}$ WAM Acceleration}
\label{app:sys}

\cref{tab:app_robolab_sweep} details single-GPU concurrency, memory efficiency, and rendering latency across resolutions on both datacenter A800-80GB and workstation RTX~4090-24GB GPUs.
For multi-node cluster evaluations ($1\text{--}64$ NVIDIA A800-SXM4-80GB GPUs across $8$ InfiniBand nodes), all baselines and \ours{} execute under identical Linux Cgroup budgets ($40$ physical CPU cores and $640$\,GiB RAM per 8-GPU node) with \texttt{/dev/shm} barrier synchronization ($>98.8\%$ temporal overlap), verifying that shared static scene caches convert raw throughput into $8.75\times$ faster Iso-SR wall-clock convergence and $2\times$ higher equal-time unseen success across visual PPO and OpenFlyV2 flow post-training.

\begin{table}[H]
  \caption{\textbf{Single-GPU resolution and concurrency sweep across datacenter A800 and workstation RTX~4090 GPUs.}
  Attached in two lines to \texttt{NVlabs/RoboLab} or run standalone on complex indoor buildings, \ours{} shrinks rendering from $>90\%$ of step time to under $1\%$ and scales concurrency to $40{,}960\text{--}65{,}535$ worlds per GPU ($^\dagger$default compute-only cluster driver without display Vulkan pipelines).}
  \label{tab:app_robolab_sweep}
  \centering
  {\small\spatialrttablestyle
  \resizebox{\textwidth}{!}{%
  \begin{tabular}{lllcrrrc}
    \toprule
    \sffamily\textbf{Backend} & \sffamily\textbf{Simulator \& Scene Setting} & \sffamily\textbf{GPU} & \sffamily\textbf{Res.} & \sffamily\textbf{Max Envs ($\uparrow$)} & \sffamily\textbf{Total VRAM} & \sffamily\textbf{Peak FPS ($\uparrow$)} & \sffamily\textbf{Render Share / Latency ($\downarrow$)} \\
    \midrule
    \multirow{7}{*}{\textbf{Graphics}}
      & RoboLab~\citeyearpar{yang2026robolab} (Hydra RTX)$^\dagger$ & A800 & $128^2$ & $0^\dagger$ & -- & $0^\dagger$ & Fails on headless driver$^\dagger$ \\
      & Unreal Engine~5.8.2 (City) & A800 & $256^2$ & $8$ & $18.40$\,GiB & $405$ & $>95\%$ of step time \\
      & Unreal Engine~5.8.2 (Indoor MP3D) & RTX~4090 & $128^2$ & $16$ & $0.66$\,GiB & $408$ & $>98\%$ of step time \\
      & MuJoCo~\citeyearpar{todorov2012mujoco} (EGL Offscreen) & A800 & $128^2$ & $64$ & $1.42$\,GiB & $1{,}419$ & $>94\%$ of step time \\
      & MuJoCo~\citeyearpar{todorov2012mujoco} (EGL Offscreen) & RTX~4090 & $128^2$ & $32$ & $1.16$\,GiB & $2{,}181$ & $>93\%$ of step time \\
      & Isaac Sim~6.2~\citeyearpar{mittal2023orbit} (Indoor MP3D) & RTX~4090 & $128^2$ & $1{,}024$ & $10.47$\,GiB & $4{,}847$ & $96.8\%$ of step ($199.7$\,ms / 1K) \\
      & Isaac Sim~6.2~\citeyearpar{mittal2023orbit} (Indoor MP3D) & RTX~4090 & $80^2$ & $2{,}048$ & $9.13$\,GiB & $10{,}999$ & $90.9\%$ of step ($82.7$\,ms / 1K) \\
    \midrule
    \multirow{6}{*}{\textbf{\ours{}}}
      & \textbf{RoboLab~\citeyearpar{yang2026robolab} + \ours{} (2-Line, 2-Cam)} & \textbf{A800} & $\mathbf{128^2}$ & $\mathbf{2{,}048}$ & $\mathbf{13.93}$\,\textbf{GiB} & \csoft{$\mathbf{154{,}613}$} & \cbest{0.86\% of step (6.47\,ms / 1K)} \\
      & \textbf{\ours{} + 11-Link Robot (HD)} & \textbf{A800} & $\mathbf{256^2}$ & \csoftb{40,960} & $70.53$\,GiB & $56{,}716$ & $17.6$\,ms / 1K views \\
      & \textbf{\ours{} + 11-Link Robot} & \textbf{A800} & $\mathbf{128^2}$ & \cbest{65,535} & $28.60$\,GiB & \csoftb{220,075} & $4.54$\,ms / 1K views \\
      & \textbf{\ours{} + 11-Link Robot} & \textbf{RTX~4090} & $\mathbf{128^2}$ & $\mathbf{8{,}192}$ & \csoft{$\mathbf{3.84}$\,\textbf{GiB}} & \csoftb{405,913} & \csoftb{2.46\,ms / 1K views} \\
      & \textbf{\ours{} Static + ESDF} & \textbf{A800} & $\mathbf{80^2}$ & \cbest{65,535} & $11.52$\,GiB & \csoftb{543,764} & \csoftb{1.84\,ms / 1K views} \\
      & \textbf{\ours{} Static + ESDF} & \textbf{RTX~4090} & $\mathbf{80^2}$ & \cbest{65,535} & \csoftb{5.02\,GiB} & \cbest{1,007,072} & \cbest{0.99\,ms / 1K views} \\
    \bottomrule
  \end{tabular}}}
\end{table}

\cref{tab:app_wam_amdahl} benchmarks unmodified $5.8\text{B}$ LingBot-VA~\cite{li2026lingbotva} and $6.02\text{B}$ Fast-WAM (\texttt{Wan2.2-TI2V-5B} + \texttt{ActionDiT}, verified exact \texttt{bfloat16} parity across batched rollouts)~\cite{yuan2026fastwam} under dual $224{\times}224$ shoulder and wrist cameras and $500$\,Hz frictional \texttt{BananaInBowl} manipulation.
Decoupling visual rendering into a sub-megabyte CUDA operator enables single-process co-residency of $6\text{B}$ foundation models and $20.2\text{M}$-triangle UE~5.8.2 scenes on headless $80$\,GiB A800 GPUs, cutting multi-frame rollout rendering by $4.3{\times}$--$5.6{\times}$ ($2.44\times$ faster trajectory collection at fixed batch) and reclaiming $6\text{--}10$\,GiB of graphics VRAM to expand batch concurrency for $3.29\times$ higher coupled video-action training throughput ($418.1$\,SPS).

\begin{table}[H]
  \caption{\textbf{Co-resident $6\text{B}$ world-action model deployment and multi-frame online co-training on headless A800 GPUs.}
  Coupled closed-loop to $500$\,Hz 7-DoF Franka frictional dynamics inside a $20.2\text{M}$-triangle UE~5.8.2 Mansion ($256$ parallel worlds), \ours{} eliminates heavyweight graphics contexts ($^\dagger$compute-only cluster driver) and accelerates multi-frame rollout collection and coupled video-action post-training.}
  \label{tab:app_wam_amdahl}
  \centering
  {\small\spatialrttablestyle
  \resizebox{\textwidth}{!}{%
  \begin{tabular}{llcccc}
    \toprule
    \sffamily\textbf{World-Action Model \& Workload} & \sffamily\textbf{GPUs} & \sffamily\textbf{Visual Quality} & \sffamily\textbf{Baseline Render} & \sffamily\textbf{\ours{} Render ($\downarrow$)} & \sffamily\textbf{System Speedup / Outcome ($\uparrow$)} \\
    \midrule
    Native RoboLab~\citeyearpar{yang2026robolab} + $6\text{B}$ WAM$^\dagger$ & $1{\times}$A800 & Hydra RTX & Fails to start$^\dagger$ & -- & $0$\,FPS (Driver blocked)$^\dagger$ \\
    LingBot-VA ($5.8\text{B}$)~\citeyearpar{li2026lingbotva} Closed-Loop & $1{\times}$A800 & UE~5.8.2 Mansion & $3.6$\,ms (Bare EGL) & \csoft{$3.1$\,ms ($1.2\times$)} & \csoftb{In-Process 80\,GiB Co-Residency} \\
    Fast-WAM ($6.02\text{B}$)~\citeyearpar{yuan2026fastwam} $32$-Step Rollout & $8{\times}$A800 & UE~5.8.2 Mansion & $1{,}765.0$\,ms ($69.6\%$) & \csoftb{316.1\,ms (5.6\texttimes{})} & \cbest{2.44\texttimes{} Rollout \normalfont($7{,}319$\,steps/s)} \\
    Fast-WAM ($6.02\text{B}$)~\citeyearpar{yuan2026fastwam} Online Co-Training & $1{\times}$A800 & UE~5.8.2 Mansion & $238.6$\,ms ($19.2\%$) & \csoftb{55.9\,ms (4.3\texttimes{})} & \cbest{3.29\texttimes{} Coupled \normalfont($418.1$\,SPS)} \\
    \bottomrule
  \end{tabular}}}
\end{table}

\section{Indoor Baselines, Horizon Calibration \& 11/11 R2R-CE Audit}
\label{app:r2r}

\cref{tab:app_indoor_7models} evaluates seven representative indoor navigation policies trained in \ours{} in $0.9\text{--}15.2$\,min and deployed zero-shot into live UE~5.8.2 under calibrated continuous ($T_{\max}{=}90$ at $1.0$\,m/s) and discrete ($T_{\max}{=}350$ at $0.25$\,m, $10^\circ\text{--}15^\circ$) control horizons.
For full-scale 72-building R2R-CE (\cref{tab:full72_houses}), our $55.92\text{M}$-parameter CMA+PM policy pairs ResNet-50 RGB and Depth encoders with a BiLSTM instruction encoder, 2-layer GRU-512 cross-modal attention, and a Progress Monitor, operating with zero goal-coordinate or GPS-compass privilege over a $3.0$\,cm ESDF.
Trained in $69.7$\,min via online interactive DAgger across all $61$ training buildings co-resident in GPU memory on $8$ A800 GPUs, the frozen policy generalizes zero-shot across all $11/11$ held-out unseen buildings in live native UE~5.8.2 ($28.4\%$ SR, $37.5\%$ OSR, $0.255$ SPL).

\begin{table}[H]
  \centering
  \begin{minipage}[t]{0.495\textwidth}
    \caption{\textbf{Indoor navigation policies trained in \ours{} and evaluated zero-shot in live UE~5.8.2.}}
    \label{tab:app_indoor_7models}
    \centering
    {\footnotesize\spatialrttablestyle
    \resizebox{\linewidth}{!}{%
    \begin{tabular}{lcccc}
      \toprule
      \sffamily\textbf{Policy} & \sffamily\textbf{Train Time} & \sffamily\textbf{\ours{} SR} & \sffamily\textbf{Live UE5 SR} & \sffamily\textbf{Live UE5 SPL} \\
      \midrule
      PointNav~\citeyearpar{savva2019habitat} & \cbest{0.9\,min} & \cbest{54.2\%$^*$} & -- & -- \\
      NavRL-RGBD~\citeyearpar{xu2025navrl} & $3.4$\,min & \csoft{\ul{$47.9\%$}} & \cbest{43.8\%} & \cbest{0.438} \\
      S2E~\citeyearpar{s2e2026iclr} & $4.1$\,min & \csoft{$45.8\%$} & \csoft{\ul{$37.5\%$}} & \csoft{\ul{$0.374$}} \\
      ViNT~\citeyearpar{shah2023vint} & $3.9$\,min & $43.8\%$ & $31.3\%$ & $0.292$ \\
      VLN-CE (3-House)~\citeyearpar{krantz2020vlnce} & $15.2$\,min & $33.3\%$ & $31.3\%$ & $0.282$ \\
      X-NavDP~\citeyearpar{xnavdp2025shail} & \csoft{$3.3$\,min} & $21.9\%$ & $25.0\%$ & $0.247$ \\
      DD-PPO~\citeyearpar{wijmans2020ddppo} & $8.7$\,min & $37.5\%$ & $18.8\%$ & $0.163$ \\
      \bottomrule
    \end{tabular}}}
    \vskip 1.5pt
    {\scriptsize\color{trmuted} $^*$Unseen Matterport3D geometric split in \ours{} ($0.491$ SPL).\par}
  \end{minipage}\hfill
  \begin{minipage}[t]{0.48\textwidth}
    \caption{\textbf{Per-building zero-shot results across all $11$ held-out \texttt{Val-Unseen} R2R-CE houses in live UE~5.8.2.}}
    \label{tab:full72_houses}
    \centering
    {\footnotesize\spatialrttablestyle
    \resizebox{\linewidth}{!}{%
    \begin{tabular}{lclc}
      \toprule
      \sffamily\textbf{Unseen House} & \sffamily\textbf{Live UE5 SR} & \sffamily\textbf{Unseen House} & \sffamily\textbf{Live UE5 SR} \\
      \cmidrule(r){1-2}\cmidrule(l){3-4}
      \texttt{TbHJrupSAjP} & \cbest{50.0\%} & \texttt{Z6MFQCViBuw} & \csoft{$25.0\%$} \\
      \texttt{X7HyMhZNoso} & \cbest{50.0\%} & \texttt{zsNo4HB9uLZ} & \csoft{$25.0\%$} \\
      \texttt{2azQ1b91cZZ} & \csoftb{37.5\%} & \texttt{8194nk5LbLH} & $12.5\%$ \\
      \texttt{x8F5xyUWy9e} & \csoftb{37.5\%} & \texttt{oLBMNvg9in8} & $12.5\%$ \\
      \texttt{EU6Fwq7SyZv} & \csoft{$25.0\%$} & \texttt{pLe4wQe7qrG} & $12.5\%$ \\
      \texttt{QUCTc6BB5sX} & \csoft{$25.0\%$} & \textbf{All 11/11 ($88$ ep)} & \cbest{28.4\% \normalfont($0.255$ SPL)} \\
      \bottomrule
    \end{tabular}}}
  \end{minipage}
\end{table}

\section{Complete 3D Canyon \& Official OpenFlyV2 Aerial-VLN Results}
\label{app:aerial}

\begin{figure}[H]
  \centering
  \includegraphics[width=\textwidth,trim=2.0bp 3.5bp 2.0bp 1.8bp,clip]{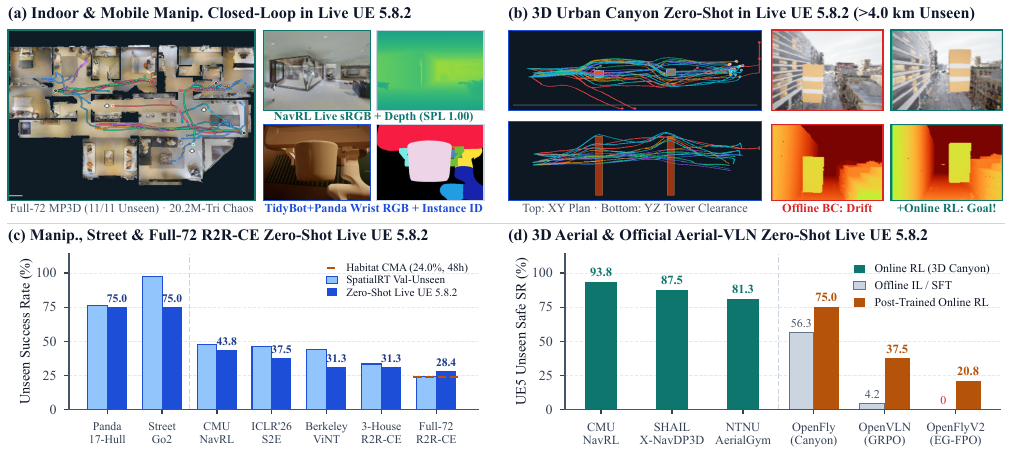}
  \caption{\textbf{Zero-shot closed-loop deployment in live native Unreal Engine~5.8.2 (\ours{} disabled at test time).}
  \emph{(a)} Live UE~5.8.2 Vulkan rollouts across unseen Matterport3D houses and mobile manipulation.
  \emph{(b)} Unseen 3D skyscraper canyon trajectories under turbulent gusts and dynamic intruder UAVs, contrasting offline imitation drift against online RL goal arrival.
  \emph{(c--d)} Summary of zero-shot live UE~5.8.2 transfer across manipulation, doorway locomotion, 72-building R2R-CE, 3D canyons, and urban Aerial-VLN.}
  \label{fig:zeroshot}
\end{figure}

\cref{fig:zeroshot} and \cref{tab:app_aerial_full} detail cross-engine validation and zero-shot live UE~5.8.2 flight outcomes across three complementary benchmarks:
(i) the official $100$-episode OpenFlyV2~\cite{openflyv2_2026} urban benchmark using the released $1.10\text{B}$-parameter \texttt{AeroBrain-1B} VLA ($233.1\text{M}$ Flow Action Expert + Qwen3.5-0.8B backbone, $896{\times}896$ at $\text{FOV}{=}90^\circ$, $25.0$\,m stopping radius, $T_{\max}{=}200$);
(ii) $7$-district strict-horizon ($5.0$\,m stopping radius) Aerial-VLN ($240$ live flights, frozen Qwen3.5-4B instruction embeddings, zero goal-coordinate privilege); and
(iii) unseen $>4.0$\,km 3D skyscraper corridors under $5.5$\,m/s turbulent gusts and dynamic intruder UAVs ($168$ live UE~5.8.2 flights, reaching $93.8\%$ collision-free arrival with safety-critic \texttt{NavRL}).
On all $100$ official OpenFlyV2 tasks, unmodified \texttt{AeroBrain-1B} attains $76.0\%$ SR ($84.0\%$ OSR, $0.754$ SPL, $24.5$\,m NE) in \ours{} versus $73.0\%$ SR ($79.0\%$ OSR, $0.722$ SPL, $24.8$\,m NE, $2.0\%$ collision) in live native UE~5.8.2, while sustaining $501{,}579$\,FPS across $256{\times}256$ urban scene caches at $3.48$\,GiB/GPU ($25.55$\,dB off-probe PSNR, $0.854$ SSIM).
Co-residing \texttt{AeroBrain-1B}, VLM prefix cache, and \ours{} scene caches in-process across $8$ A800 GPUs ($63$ corridor caches partitioned by a $\ge 717.8$\,m East--West spatial buffer into \texttt{Train-West} and zero-overlap held-out \texttt{Unseen-East}, $N{=}25$) cuts online environment simulation time from $1{,}709.9$\,s to $4.3$\,s ($397.7\times$ simulation speedup; $10.8$\,min active Flow-GRPO loop plus $3.6$\,min one-time VLM prefix caching = $14.4$\,min vs.\ $46.4$\,min total $1.1\text{B}$ VLA wall-clock, $3.22\times$ E2E), lifting zero-shot live-UE~5.8.2 arrival on \texttt{Unseen-East} from $68.0\%$ to $80.0\%$ ($+12.0$\,pp; $88.0\%$ OSR, $0.800$ SPL) with $0.0\%$ collisions.

\begin{table}[H]
  \caption{\textbf{Complete cross-engine parity and zero-shot live native UE~5.8.2 flight evaluation.}
  Across official $1.10\text{B}$ OpenFlyV2 (\texttt{AeroBrain-1B}), strict-horizon seven-district Aerial-VLN, and turbulent 3D skyscraper canyons, policies post-trained online in \ours{} transfer zero-shot to live UE~5.8.2 with higher arrival rates and markedly lower collisions.}
  \label{tab:app_aerial_full}
  \centering
  {\small\spatialrttablestyle
  \resizebox{\textwidth}{!}{%
  \begin{tabular}{lllcccccc}
    \toprule
    & & & \multicolumn{2}{c}{\sffamily\textbf{\ours{} Eval}} & \multicolumn{4}{c}{\cellcolor{trhlsoft}\sffamily\textbf{Zero-Shot Live Native UE~5.8.2}} \\
    \cmidrule(lr){4-5} \cmidrule(lr){6-9}
    \sffamily\textbf{Benchmark} & \sffamily\textbf{Policy} & \sffamily\textbf{Protocol / Paradigm} & \sffamily\textbf{SR ($\uparrow$)} & \sffamily\textbf{SPL ($\uparrow$)} & \sffamily\textbf{SR ($\uparrow$)} & \sffamily\textbf{OSR ($\uparrow$)} & \sffamily\textbf{SPL ($\uparrow$)} & \sffamily\textbf{Collision ($\downarrow$)} \\
    \midrule
    \multirow{3}{*}{\textbf{OpenFlyV2 ($25$\,m)}}
      & \texttt{AeroBrain-1B}~\citeyearpar{openflyv2_2026} (Parity) & All $100$ Official Tasks & $76.0\%$ & $0.754$ & $73.0\%$ & $79.0\%$ & $0.722$ & $2.0\%$ \\
      & \texttt{AeroBrain-1B}~\citeyearpar{openflyv2_2026} (Pretrained) & Held-Out Unseen Split & $72.0\%$ & $0.720$ & $68.0\%$ & $76.0\%$ & $0.680$ & $4.0\%$ \\
      & \textbf{\texttt{AeroBrain-1B}~\citeyearpar{openflyv2_2026} + \ours{} (Ours)} & \textbf{Online Flow-GRPO~\citeyearpar{liu2025flowgrpo} ($10.8$\,min)} & \cbest{81.7\%$^*$} & \cbest{0.807$^*$} & \cbest{80.0\%} & \cbest{88.0\%} & \cbest{0.800} & \cbest{0.0\%} \\
    \midrule
    \multirow{4}{*}{\textbf{Aerial-VLN ($5$\,m)}}
      & OpenFlyV2-SFT~\citeyearpar{openflyv2_2026} & Offline Flow SFT & $18.8\%$ & $0.188$ & $0.0\%$ & $0.0\%$ & $0.000$ & $100.0\%$ \\
      & \textbf{OpenFlyV2~\citeyearpar{openflyv2_2026} + \ours{} (Ours)} & \textbf{Online EG-FPO~\citeyearpar{openflyv2_2026}} & \ul{$22.9\%$} & \ul{$0.229$} & \csoft{\ul{$20.8\%$}} & \csoft{\ul{$25.0\%$}} & \csoft{\ul{$0.205$}} & \cbest{12.5\%} \\
      & OpenVLN-IL~\citeyearpar{wang2024traveluav} & Offline Imitation & $2.1\%$ & $0.021$ & $4.2\%$ & $8.3\%$ & $0.042$ & $91.7\%$ \\
      & \textbf{OpenVLN~\citeyearpar{wang2024traveluav} + \ours{} (Ours)} & \textbf{Online Group GRPO~\citeyearpar{shao2024deepseekmath}} & \cbest{25.0\%} & \cbest{0.250} & \cbest{37.5\%} & \cbest{41.7\%} & \cbest{0.362} & \csoft{\ul{$20.8\%$}} \\
    \midrule
    \multirow{5}{*}{\textbf{3D Canyons}}
      & OpenFly-IL~\citeyearpar{gao2025openfly} & Offline Imitation & $37.5\%$ & $0.369$ & $56.3\%$ & -- & $0.556$ & $43.8\%$ \\
      & \textbf{OpenFly-IL~\citeyearpar{gao2025openfly} + \ours{} (Ours)} & \textbf{Online PPO~\citeyearpar{schulman2017ppo}} & $91.7\%$ & $0.895$ & \csoft{$75.0\%$} & -- & \csoft{$0.750$} & $25.0\%$ \\
      & Aerial Gym PPO~\citeyearpar{kulkarni2025aerialgym} & Online PPO (GRU) & $93.8\%$ & $0.914$ & \csoft{$81.3\%$} & -- & \csoft{$0.813$} & $18.8\%$ \\
      & X-NavDP-3D~\citeyearpar{xnavdp2025shail} & 3D Diffusion + RL & \ul{$93.8\%$} & \ul{$0.921$} & \csoftb{\ul{87.5\%}} & -- & \csoftb{\ul{0.866}} & \csoft{\ul{$12.5\%$}} \\
      & \textbf{NavRL~\citeyearpar{xu2025navrl} + \ours{} (Ours)} & \textbf{Safety-Critic PPO~\citeyearpar{xu2025navrl}} & \cbest{97.9\%} & \cbest{0.953} & \cbest{93.8\%} & -- & \cbest{0.912} & \cbest{0.0\%} \\
    \bottomrule
  \end{tabular}}}
  \vskip 2pt
  {\scriptsize\color{trmuted} $^*$Validation score on the online training split prior to zero-shot live native UE~5.8.2 evaluation on held-out \texttt{Unseen-East}.\par}
\end{table}

\end{document}